\RequirePackage{iftex}
\ifPDFTeX\pdfoutput=1\fi
\PassOptionsToPackage{hyperfootnotes=false}{hyperref}
\documentclass[a4paper,11pt,onecolumn]{personalarxiv}
\ifXeTeX\microtypesetup{tracking=false}\fi
\usepackage{mathtools,needspace}
\usepackage{colortbl,float,placeins}
\definecolor{ink}{HTML}{202E3B}
\definecolor{accent}{HTML}{087E83}
\newcommand{\sg}{\operatorname{sg}}
\newcommand{\softmax}{\operatorname{softmax}}
\newcommand{\sigmoid}{\operatorname{sigmoid}}
\newcommand{\CE}{\operatorname{CE}}
\newcommand{\RMS}{\operatorname{RMSNorm}}
\newcommand{\concat}{\mathbin{\Vert}}
\title{Continuous Diffusion Language Models\texorpdfstring{\\}{ }Can Beat GPTs on Intelligence Tasks}
\papershorttitle{CDLMs Beat GPT}

\newcommand{\ours}{FloMoT}

\author[1,2]{Yujian Chen\thanks{Email: \href{mailto:yj_chen@stu.pku.edu.cn}{\texttt{yj\_chen@stu.pku.edu.cn}}}}
\author[1,4]{Hao Jiang}
\author[1,3]{Mingzhi Zhang}
\author[6]{Yimeng Chen}
\author[7]{\authorcr Guang Cheng}
\author[5]{Weijian Luo\thanks{Corresponding author: \href{mailto:pkulwj1994@icloud.com}{\texttt{pkulwj1994@icloud.com}}}}
\author[1,4]{Tianyang Hu\thanks{Corresponding author: \href{mailto:hutianyang@cuhk.edu.cn}{\texttt{hutianyang@cuhk.edu.cn}}}}

\affil[1]{Polyadic Research Group}
\affil[2]{School of Computer Science, Peking University}
\affil[3]{School of Mathematical Sciences, Peking University}
\affil[4]{SAGA Lab, The Chinese University of Hong Kong, Shenzhen}
\affil[5]{Dots Studio, Xiaohongshu}
\affil[6]{King Abdullah University of Science and Technology (KAUST)}
\affil[7]{Dept of Statistics and Data Science, University of California, Los Angeles}
\paperpdfauthor{Yujian Chen, Hao Jiang, Mingzhi Zhang, Yimeng Chen, Guang Cheng, Weijian Luo, Tianyang Hu}

\makeatletter
\@namedef{@sep5}{}
\let\OriginalAuthorList\AB@authlist
\renewcommand{\AB@authlist}{%
  \noindent\parbox[b]{\linewidth}{%
    \centering
    \OriginalAuthorList\par
  }%
}
\makeatother

\begin{document}
\maketitle

\begin{abstract}
Continuous diffusion language models (CDLMs) generate multiple text tokens by jointly denoising continuous token representation sequences. This multi-token prediction property distinguishes CDLMs from autoregressive (AR) GPT-style large language models, which generate one token at a time. 
% Yet on representative intelligence tasks, e.g., code generation and mathematical reasoning, existing CDLMs have typically trailed matched autoregressive (AR) baselines or relied on AR next-token prediction (NTP) verifiers at inference.
% \emph{Can a general CDLM outperform the AR baseline on code and math tasks?}
In this paper, we show CDLMs can outperform the AR baseline without next-token prediction (NTP) verification. We adapt a pretrained Qwen3-0.6B checkpoint into \ours{} (Flow Mixture-of-Transformers), a double-stream architecture that pairs a causal prefix encoder with a dedicated Transformer for jointly denoising the continuous representations of the next token block.
At inference, we introduce Intrinsic Adaptive Commitment (IAC) as a decoding strategy, which uses confidence along the denoising trajectory to decide how many leading tokens to commit.
Without NTP verification, \ours{} with IAC achieves \textbf{\color{blue}52.44\%} pass@1 on HumanEval and \textbf{\color{blue}78.85\%} accuracy on GSM8K, surpassing Qwen-SFT (\textbf{\color{blue}50.61\%} and \textbf{\color{blue}78.01\%}, respectively), an AR baseline obtained by supervised fine-tuning the same checkpoint on the same instruction data.
Moreover, a CDLM trained to beat AR on its own naturally serves as a strong drafter for speculative decoding. Trained at block size $B=64$ (10 denoising steps), \ours{} averages \textbf{\color{blue}15.97/13.98} accepted draft tokens per proposal on HumanEval/GSM8K under strict greedy verification with its own NTP head, and \textbf{\color{blue}28.33/25.78} under top-$p$ verification with single-token repair---revealing substantial parallel efficiency potential.

\end{abstract}

\begin{figure}[!htbp]
\centering
\vspace{-4pt}
\includegraphics[width=\linewidth]{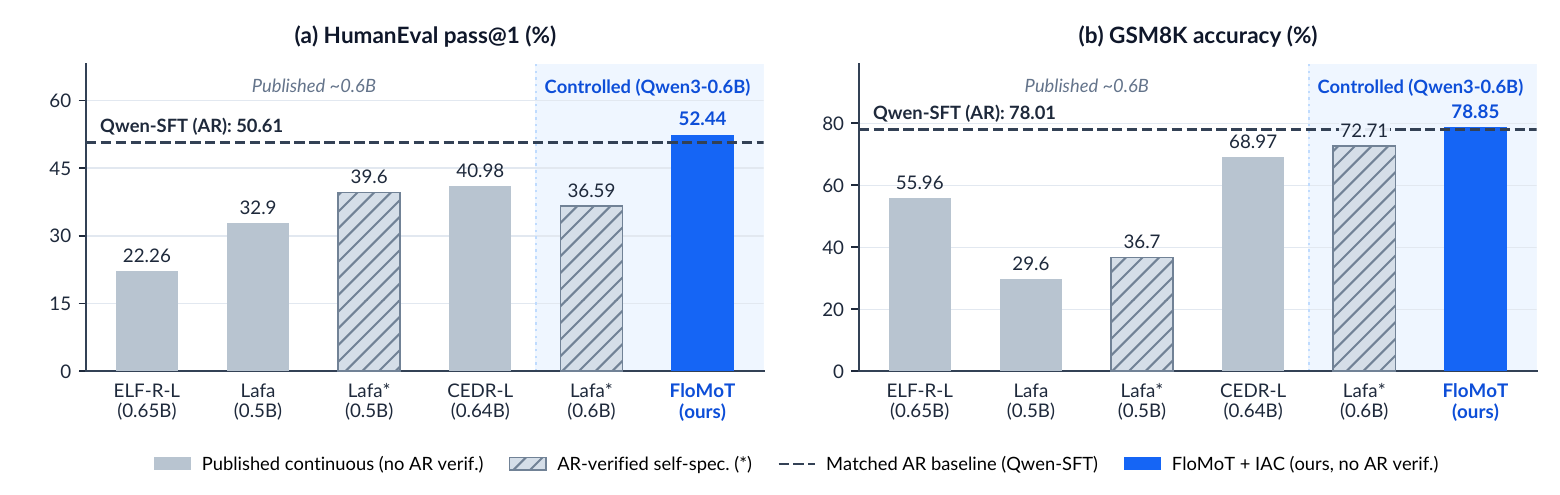}
\vspace{-6pt}
\caption{\textbf{Intelligence-task performance across $\sim$0.6B-scale models (Table~\ref{tab:main}).} Left of the divider: published $\sim$0.5B--0.65B continuous diffusion/flow baselines under their original protocols. Shaded region: controlled comparison from the same Qwen3-0.6B initialization and SFT data. Dashed lines mark the matched AR baseline (Qwen-SFT); hatched bars ($^{*}$) use inference-time AR self-speculative verification. Without any AR verification, \ours{} + IAC surpasses both all $\sim$0.6B continuous baselines and Qwen-SFT on HumanEval and GSM8K.}
\label{fig:scale06b}
\vspace{-4pt}
\end{figure}

\begin{figure}[!htbp]
\centering
\vspace{-6pt}
\includegraphics[trim=10pt 9pt 36pt 14pt,clip,width=\linewidth]{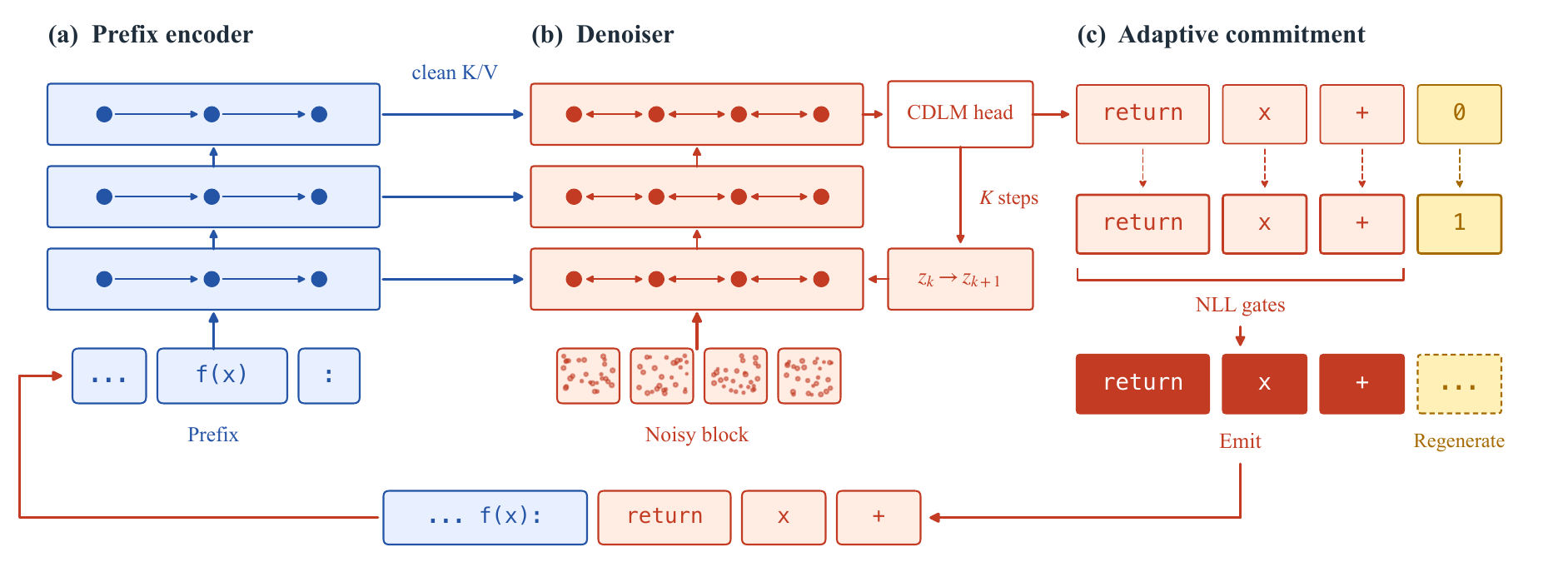}
\vspace{-4pt}
\caption{\textbf{Overview of \ours{} and its verifier-free continuous generation pipeline.} (a) A causal Transformer encodes prompt and accepted text. (b) A separate denoising Transformer receives clean keys and values at every layer and jointly refines noisy token embeddings. The local loop repeats denoising for $K$ steps; stacked boxes denote Transformer layers. The two parameter sets form a MoT-style backbone. (c) IAC reads terminal and recent-step confidence from the denoising trajectory to commit a supported prefix; the remaining suffix is regenerated. The illustrated code pieces and prediction changes are schematic. The auxiliary training head is omitted.}
\label{fig:architecture}
\end{figure}

\section{Introduction}
\label{sec:intro}

Autoregressive (AR) language models generate sequences by committing to one token at a time, with each prediction conditioned on the context and previously generated tokens. In contrast, blockwise continuous diffusion language models (CDLMs) jointly refine the noisy representations of multiple consecutive token positions through iterative denoising before emitting tokens. This allows provisional predictions at different positions to inform one another before the corresponding tokens are finalized. For example, when a function name and its arguments fall within the same block, tentative information about the arguments can inform the choice of function. Such joint refinement offers two potential advantages over autoregressive generation: improved generation quality through mutual refinement across token positions, and greater parallelism through simultaneous prediction of multiple tokens.

Early work established the feasibility of text generation through denoising continuous token representations~\citep{li2022diffusionlm,strudel2022sed}. Subsequent studies have improved continuous language modeling~\citep{chen2026langflow,yang2026replaid, luo2026langdit,jiang2026understanding} and extended continuous diffusion and flow models to code generation and reasoning~\citep{yang2026sigma,li2026elfreg,cheng2026cedr,chavan2026lafa}. However, the generation capabilities of continuous diffusion on challenging tasks remain insufficiently established. Existing continuous generators have either underperformed comparable AR baselines or relied on an AR next-token prediction (NTP) verifier at inference to correct draft errors. The latter makes it difficult to assess the capabilities of continuous diffusion itself. This motivates our central research question: \emph{Can a continuous diffusion language model outperform comparable autoregressive generation on challenging tasks using only its own denoiser and intrinsic signals?}

To investigate this question, we adopt a post-training approach that adapts a pretrained autoregressive language model to continuous diffusion. This allows us to leverage existing pretrained capabilities while providing a common starting point for comparing the two generation paradigms. Realizing the potential of continuous diffusion in this setting requires addressing two key challenges, one in model architecture and the other in inference.

The first challenge lies in adapting pretrained autoregressive architectures to the distinct modeling requirements of continuous blockwise generation. The prompt and previously emitted tokens form a clean prefix that remains fixed throughout each denoising round, allowing its representations to be reused across steps. In contrast, the noisy representations of the upcoming block change at each denoising step, benefiting from bidirectional interactions among unresolved token positions. To accommodate these different modeling requirements, we develop \ours{} (\emph{Flow Mixture-of-Transformers}), drawing on Mixture-of-Transformers~\citep{liang2025mot}. Our architecture pairs a causal prefix encoder with a dedicated bidirectional denoising Transformer, both initialized from the pretrained AR model. At each layer, the prefix encoder supplies its keys and values to the denoiser. Denoising supervision also updates the prefix encoder, allowing its representations to adapt to the needs of block prediction (Figure~\ref{fig:architecture} and Section~\ref{sec:method}).

The second challenge is to translate joint block predictions into reliable sequential generation without autoregressive verification. At inference, \ours{} repeatedly denoises blocks conditioned on the prompt and previously emitted tokens. Although a wide block allows information from later positions to inform earlier predictions, committing the entire block risks propagating uncertain tail tokens into subsequent generation. Existing approaches mitigate this issue through shorter fixed commit strides~\citep{yang2026sigma} or autoregressive verification~\citep{chavan2026lafa}. The former cannot adapt commitment length to prediction confidence, while the latter introduces a dependence on autoregressive predictions. We instead introduce \emph{Intrinsic Adaptive Commitment} (IAC), a lightweight, verifier-free rule that decouples denoising width from commitment length and adaptively determines how many leading tokens to commit. Using confidence signals from the final and recent steps of the denoising trajectory, IAC commits a leading segment of the predicted block and regenerates the remainder under the updated context (Section~\ref{sec:iac}).

\begin{figure}[t]
\centering
\includegraphics[width=\linewidth]{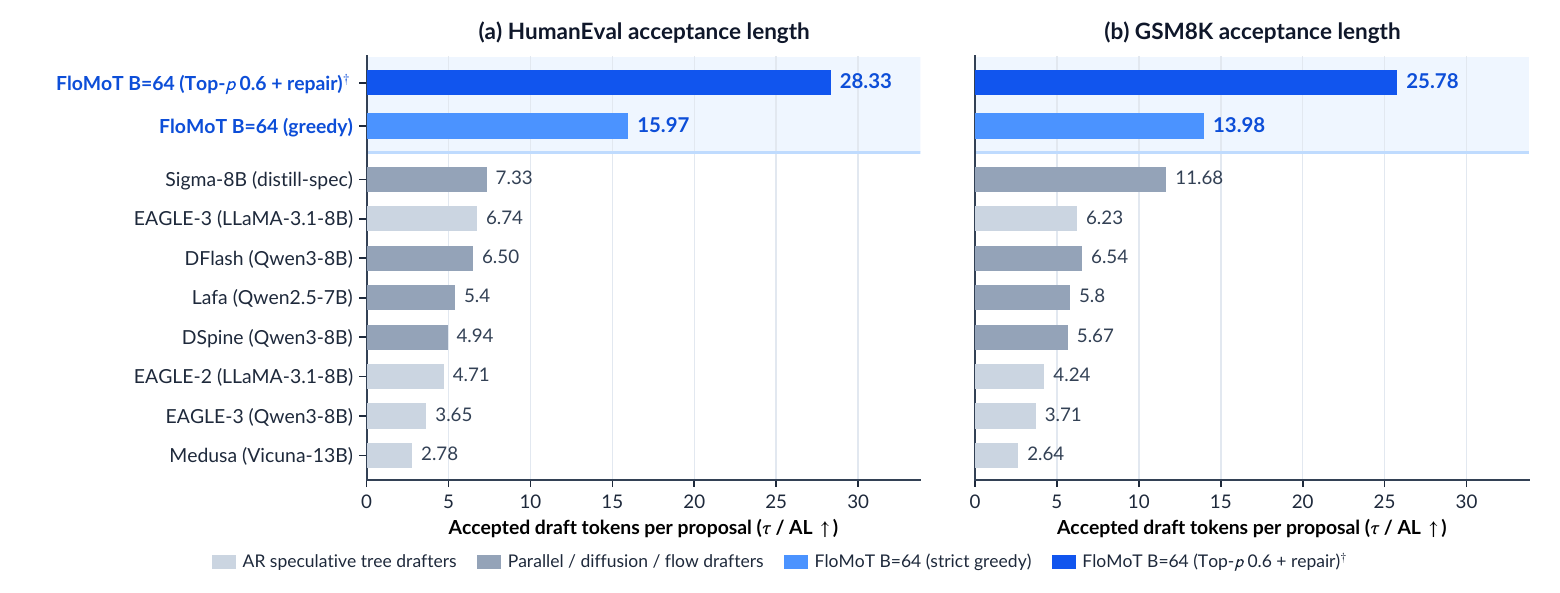}
\vspace{-6pt}
\caption{\textbf{Emergent $B=64$ acceptance length under speculative NTP verification on (a) HumanEval and (b) GSM8K.} Scaled to $B=64$ with 10 unguided Karras denoising evaluations (no distillation), \ours{} naturally attains 15.97/13.98 accepted draft tokens per proposal under strict greedy verification---already more than doubling autoregressive tree drafters and surpassing 7B--8B parallel/diffusion drafters including distilled Sigma-8B---and reaches 28.33/25.78 with Top-$p$ 0.6 single-token internal repair ($^{\dagger}$relaxes exact greedy verification; full protocol and accuracy ablations in Table~\ref{tab:spec_potential} and Appendix~\ref{app:b64_spec}).}
\label{fig:headline_results}
\vspace{-6pt}
\end{figure}

Our experiments on code generation and mathematical reasoning show that continuous diffusion can outperform comparable autoregressive generation without NTP verification. We compare \ours{} + IAC with an autoregressively fine-tuned baseline (Qwen-SFT), starting from the same pretrained Qwen3-0.6B checkpoint~\citep{yang2025qwen3} and using the same instruction data. On HumanEval~\citep{chen2021humaneval} and GSM8K~\citep{cobbe2021gsm8k}, which evaluate solutions through program execution tests and final-answer correctness, respectively, \ours{} + IAC achieves 52.44\% pass@1 and 78.85\% accuracy, compared with 50.61\% and 78.01\% for Qwen-SFT (Figure~\ref{fig:scale06b}, Table~\ref{tab:main}, and Appendix~\ref{app:protocol}). In this evaluation, the continuous diffusion head supplies every emitted token and commitment signal, with the auxiliary NTP objective serving strictly as a training regularizer. Applying the same IAC rule to our matched Lafa replication yields substantially lower performance, while introducing AR self-speculation into \ours{} slightly reduces accuracy relative to its verifier-free result. These comparisons indicate that adaptive commitment alone is insufficient to reproduce the observed performance and that AR self-speculation offers no additional accuracy benefit in our setting.

Beyond generation quality, we investigate the second potential advantage of continuous diffusion: its capacity for parallel prediction over extended token sequences. Since accurate responses can be assembled through repeated short commitments, task-level performance alone does not reveal how long a continuation the model can jointly predict before updating the clean prefix. To probe this capability, we use speculative verification, measuring the number of draft tokens accepted from a single denoised block. We scale the training and inference block width to $B=64$ without distillation, draft each block using 10 unguided Karras denoising steps, and use the retained causal NTP head as the verifier. Under strict greedy verification, \ours{} achieves an average of 15.97 and 13.98 accepted draft tokens per proposal on HumanEval and GSM8K, respectively, exceeding the reported acceptance lengths of many dedicated speculative drafters (3--12 tokens). Under Top-$p$ verification with single-token repair, these averages further increase to 28.33 and 25.78 (Figure~\ref{fig:headline_results} and Table~\ref{tab:spec_potential}). These results indicate strong parallel drafting potential and motivate further investigation of efficient generation through few-step distillation (Section~\ref{sec:efficiency_potential}).

Our main contributions are as follows:
\begin{itemize}
    \item \textbf{Surpassing autoregressive generation without NTP verification.}
    Starting from the same pretrained checkpoint and using the same instruction data, \ours{} + IAC outperforms Qwen-SFT on both HumanEval and GSM8K using only its continuous denoiser and intrinsic trajectory signals at inference (Section~\ref{sec:experiments}).

    \item \textbf{Flow Mixture-of-Transformers (\ours{}).}
    We develop a dual-branch continuous diffusion architecture that combines a causal prefix encoder with a dedicated bidirectional denoising Transformer, allowing both branches to be jointly adapted through denoising supervision (Section~\ref{sec:method}).

    \item \textbf{Intrinsic Adaptive Commitment (IAC).}
    We introduce a lightweight, verifier-free inference strategy that uses confidence signals from the final and recent steps of the denoising trajectory to adaptively determine how many leading tokens of a denoised block to commit before regenerating the remainder (Section~\ref{sec:iac}).

    \item \textbf{Long-range parallel drafting potential.}
    We show that the same continuous denoising architecture used for verifier-free generation can also serve as a strong parallel drafter, achieving longer mean acceptance lengths than reported reference values for dedicated speculative drafters while preserving the AR verifier's exact greedy output under strict greedy verification (Section~\ref{sec:efficiency_potential}).
\end{itemize}

\section{Preliminary: Continuous Diffusion Language Models}
\label{sec:setup}
Unlike autoregressive models that generate one discrete token at a time, a CDLM operates in a continuous embedding space to generate a block of $B$ tokens jointly.
Let $c$ denote the clean conditioning prefix and $y=(y_1,\ldots,y_B)$ be the next block of target tokens. Each token in the vocabulary is mapped to a continuous vector via an embedding codebook $E$. 
During training, given a noise level $\gamma$ controlling the signal-to-noise ratio (where larger $\gamma$ indicates higher noise), each target token embedding $E_{y_i}$ is corrupted by variance-preserving Gaussian noise:
\begin{equation}
z_i=\alpha(\gamma)E_{y_i}+\sigma(\gamma)\epsilon_i, \qquad \epsilon_i\sim\mathcal{N}(0,I),
\label{eq:main_corruption}
\end{equation}
where $\alpha(\gamma)^2+\sigma(\gamma)^2=1$ keeps the overall scale of $z_i$ consistent across noise levels.
Conditioned on the noisy embeddings $z=(z_1,\ldots,z_B)$, clean prefix $c$, and noise level $\gamma$, the denoiser predicts a discrete vocabulary distribution for each position in the block. Taking the expectation over the codebook $E$ under these predicted distributions yields continuous estimates of the clean embeddings, which are used to iteratively update the noisy state toward lower noise levels. The exact noise schedule and sampling updates are given in Appendix~\ref{app:implementation}.

At inference, generation proceeds in successive rounds of block denoising, where $c$ consists of the prompt followed by any response tokens emitted so far. At the start of each round, $c$ stays fixed while the denoiser initializes the next $B$ positions from Gaussian noise and jointly refines them over $K$ denoising steps. At step $k$, the denoiser predicts a vocabulary distribution $p_i^k$ for each position $i=1,\ldots,B$. We write $p^k=(p_1^k,\ldots,p_B^k)$ and collect the predictions across steps into the trajectory $\mathcal{P}_\theta=(p^0,\ldots,p^{K-1})$.

After denoising, a decoding rule $D$ reads out a candidate block $\widehat{y}=(\widehat{y}_1,\ldots,\widehat{y}_B)$ from the final-step distributions and determines how many leading tokens $L$ to emit. The emitted tokens are appended to $c$ to form the conditioning prefix for the next round:
\begin{equation}
(\widehat{y},L)=D(\mathcal{P}_\theta), \qquad c'=c \concat \widehat{y}_{1:L}.
\label{eq:generator}
\end{equation}
The proposal width $B$ determines how many positions are refined jointly, while the commitment length $L$ determines how far generation advances in that round. Fixed-block decoding sets $L=B$, whereas adaptive commitment selects $L$ based on confidence along the denoising trajectory (Section~\ref{sec:iac}). For example, if $B=16$ and $L=5$, only the first five candidates are appended to $c$. The next round starts from fresh noise and again refines 16 positions under the updated prefix $c'$, starting at the sixth position of the previous proposal. Thus, the 11 uncommitted positions are predicted again with the five newly emitted tokens now available as context.

\section{\ours{}: Flow Mixture-of-Transformers for Continuous Diffusion}
\label{sec:method}
Adapting a pretrained AR Transformer into a conditional CDLM raises three main design issues:
\begin{itemize}
    \item \emph{Clean vs.\ noisy representations.} The accepted prefix consists of clean discrete tokens that need stable causal representations, whereas the candidate block consists of Gaussian-corrupted embeddings whose noise level varies across steps and that require bidirectional attention.
    \item \emph{Prefix boundary continuity and noise-level variation.} Because each candidate block starts from isotropic Gaussian noise, early denoising steps receive weak signal about the exact token immediately preceding the block (a common failure mode in syntax-sensitive code and multi-digit arithmetic). At the same time, the denoiser must handle both high-noise steps (broad context aggregation) and low-noise steps (exact token selection) stably across iterations.
    \item \emph{Aligning continuous updates with discrete tokens.} Continuous denoising updates states through expected codebook embeddings before reading out discrete tokens. Training therefore needs to align these posterior-mean embeddings with the target codebook geometry without collapsing the codebook or degrading the pretrained prefix encoder.
\end{itemize}

We design \ours{} (\emph{Flow Mixture-of-Transformers}) to address these three issues directly: Section~\ref{sec:architecture} introduces our dual-branch MoT architecture; Section~\ref{sec:refinement} describes our boundary anchoring and denoising modules; and Section~\ref{sec:training} presents the training objective, gradient routing, and verifier-free inference setup. Figure~\ref{fig:architecture} summarizes the overall system.

\subsection{Dual-branch Mixture-of-Transformers architecture}
\label{sec:architecture}

\paragraph{Decoupling clean context from noisy proposals.}
Feeding both the clean prefix and the noisy candidate block through one shared Transformer forces the same attention projections, feed-forward layers, and normalization blocks to process two very different input distributions: noise-free causal prefix tokens and Gaussian-corrupted bidirectional proposals whose signal-to-noise ratio changes at every step.
Following Mixture-of-Transformers~\citep{liang2025mot}, \ours{} splits these roles into two Transformer branches initialized from copies of Qwen3-0.6B, with separate attention, feed-forward, and normalization parameters (increasing total capacity over a single branch while specializing each branch to its input stream; Table~\ref{tab:training}).

\paragraph{Jointly trained layerwise clean K/V bridge.}
A frozen or purely autoregressive prefix encoder is trained only to predict the immediate next token, rather than to organize longer-range context (such as function signatures, variable types, or intermediate arithmetic quantities) needed across an entire $B$-token block.
In \ours{}, the causal branch encodes the prompt and committed prefix under a standard causal mask and supplies clean keys and values to the denoising branch at every layer.
Denoising queries attend to this clean prefix and bidirectionally within the current noisy block, without seeing future clean answer tokens.
Backpropagating denoising gradients through this clean key/value bridge allows the prefix encoder to adapt its context representations directly for multi-token block prediction.
At inference, the committed prefix stays fixed during a round of $K$ denoising steps, so the causal branch encodes each accepted prefix token once and reuses its cached keys and values across all steps of the round.

\paragraph{Freezing the pretrained causal vocabulary interface.}
Updating the original vocabulary embeddings directly with high-noise diffusion gradients can distort the pretrained representations inherited from Qwen3-0.6B.
We therefore freeze the original causal input embedding and tied output head (regularized by auxiliary next-token supervision during training), while giving the denoising branch its own trainable diffusion codebook and output projection.
This preserves the pretrained vocabulary interface in the prefix branch while letting the denoiser learn a continuous embedding space tailored to denoising.

\subsection{Boundary anchoring and continuous denoising modules}
\label{sec:refinement}
While separating the two branches avoids clean--noisy parameter interference, iterative denoising in continuous embedding space still faces four specific issues inside the denoising branch. \ours{} addresses each with a lightweight stabilization module (detailed in Appendix~\ref{app:architecture}--\ref{app:anchoring}):

\paragraph{Normalized trainable codebook.}
The variance-preserving Gaussian corruption (Eq.~\eqref{eq:main_corruption}) assumes comparable signal norm across tokens.
If the row norms of a trainable diffusion codebook $E$ vary freely, high-norm tokens are less affected by noise than low-norm tokens, skewing the effective noise schedule across the vocabulary.
\ours{} normalizes every row of $E$ to fixed norm $\sqrt{d}$ so that Gaussian noise acts uniformly across all tokens.

\paragraph{Predecessor anchoring.}
In syntax-sensitive code (indentation, brackets, identifier continuations) and arithmetic (multi-digit values, operator transitions), an early mismatch at the first slot of a noisy block $b$ often propagates across the entire block. To anchor the boundary, before self-conditioning, \ours{} interpolates the denoiser input toward the normalized codebook embedding of the last clean token immediately preceding block $b$, with weight $t_b=\sigmoid(\gamma_b/2)$, where $\gamma_b$ is the noise level of block $b$ (recall that larger $\gamma_b$ indicates higher noise, so $t_b$ is large at high noise and vanishes as noise approaches zero). This anchoring modifies only the network input and leaves the underlying variance-preserving diffusion state $z$ unchanged.

\paragraph{Dynamic self-conditioning.}
Without carrying predictions across steps, multi-step continuous denoising tends to oscillate between competing tokens; conversely, feeding back raw uncertain estimates at high noise reinforces early errors.
During training, \ours{} combines entropy-based confidence gating---downweighting high-entropy, uncertain positions---with dynamic modulation of the self-conditioning feedback based on the block's current state and conditioning context.
At inference, each step reuses the preceding denoiser posterior directly, stabilizing refinement without adding extra forward passes.

\paragraph{Noise-adaptive attention and routing.}
Unlike an autoregressive Transformer that always sees clean tokens, a continuous denoiser reuses the same parameters across the entire noise range: high-noise steps pool broad context to decide block-level structure, whereas low-noise steps focus on specific prefix cues and local neighbors to select exact tokens.
A fixed attention temperature and a single residual path make it harder to serve both regimes well.
\ours{} therefore adds three lightweight controls to the denoising branch:
(i)~\emph{noise-conditioned head temperatures}, which scale each attention head's queries as a function of the block noise level $\gamma_b$ so attention sharpens as noise decreases;
(ii)~\emph{headwise output gating}, which scales each head's output from its normalized input to emphasize heads useful at the current step and suppress noisy ones; and
(iii)~\emph{two-stream residual routing}, which maintains two bounded, dynamically weighted residual streams across attention and feed-forward sublayers so coarse block-level draft states and fine local cues can be combined without overwriting one another.

\subsection{Training objective and gradient routing}
\label{sec:training}
Training must supervise discrete token accuracy, calibrate the continuous posterior means used during iterative denoising, and regularize the prefix encoder as its key/value bridge adapts.
We partition each response into consecutive blocks, sample a block-level noise coordinate $\gamma$ from an independently trained noise proposal, and corrupt the answer embeddings via Eq.~\eqref{eq:main_corruption} conditioned on the preceding clean prefix.
The denoising branch is trained to recover the corrupted block, while the causal prefix branch receives an auxiliary answer-only next-token prediction (NTP) loss. The overall network objective is
\begin{equation}
 \mathcal L_{\rm network}=\mathcal L_{\rm D}+\mathcal L_{\rm NTP}+\lambda\mathcal L_{\rm emb},
 \label{eq:main_objective}
\end{equation}
where $\mathcal L_{\rm D}$ and $\mathcal L_{\rm NTP}$ have unit weight and $\lambda\ge 0$ weights the posterior-mean embedding reconstruction loss $\mathcal L_{\rm emb}$ against token cross-entropy; in our implementation we set $\lambda=0.3$ throughout training.

\paragraph{Role of each loss term.}
Denoising cross-entropy $\mathcal L_{\rm D}$ supervises discrete token identity, while $\mathcal L_{\rm emb}$ aligns the denoiser's continuous clean-state estimate (the posterior mean over codebook embeddings) with the target embeddings used in each denoising update.
Meanwhile, $\mathcal L_{\rm NTP}$ (with frozen causal embeddings and tied head) stabilizes the prefix encoder during joint training.

\paragraph{Gradient routing.}
If reconstruction gradients updated the trainable codebook $E$, the model could reduce $\mathcal L_{\rm emb}$ trivially by shrinking pairwise distances between token embeddings and collapsing the codebook.
We therefore pass only $\mathcal L_{\rm D}$ gradients to $E$, while the denoising Transformer, refinement modules, and clean key/value bridge receive both $\mathcal L_{\rm D}$ and $\mathcal L_{\rm emb}$ gradients.
Appendix~\ref{app:implementation} details the exact reconstruction objective, gradient routing, learned noise proposal, training self-conditioning, and EMA weights.
% All Group~A models use the exact same optimization iterations and instruction-data budget (120,000 updates, effective batch size 96, 4.87B non-padding input tokens; Section~\ref{sec:training_efficiency} and Appendix Table~\ref{tab:training}).

\begin{remark}[Verifier-free inference]
    In our main evaluation, $\mathcal L_{\rm NTP}$ serves strictly as a training-time regularizer. At inference, the causal branch acts only as a clean-prefix encoder and the auxiliary NTP head is never called, so every token is read from the diffusion head's final conditional logits (the retained NTP head is invoked separately only when ablating self-speculation at $B=16$ in Section~\ref{sec:decoding} and measuring acceptance length at $B=64$ in Section~\ref{sec:efficiency_potential}).
    % During denoising, prefix guidance further strengthens conditioning by combining conditional and prefix-dropped estimates from the same \ours{} model.
\end{remark}

\section{Beyond Fixed-Length Decoding: Intrinsic Adaptive Commitment}
\label{sec:iac}
\label{sec:readout}
With the architecture and training recipe of Section~\ref{sec:method}, \ours{} generates text by iteratively denoising a block of $B$ noisy embeddings conditioned on the accepted prefix.
Unlike an autoregressive decoder that outputs a single distribution for one next token, continuous denoising produces a trajectory of conditional distributions $\mathcal P_\theta=(p^0,\ldots,p^{K-1})$ across all $B$ positions.
Refining a wider block such as $B=16$ lets later positions inform earlier ones, but positions within a block rarely converge at the same rate: routine syntax often stabilizes early, while a branch condition, variable name, or digit near the end of the block remains uncertain.
Committing the full block ($L=B$) therefore forces uncertain tail tokens into the context and propagates errors into subsequent rounds.

\begin{figure}[htbp]
\centering
\includegraphics[width=\linewidth]{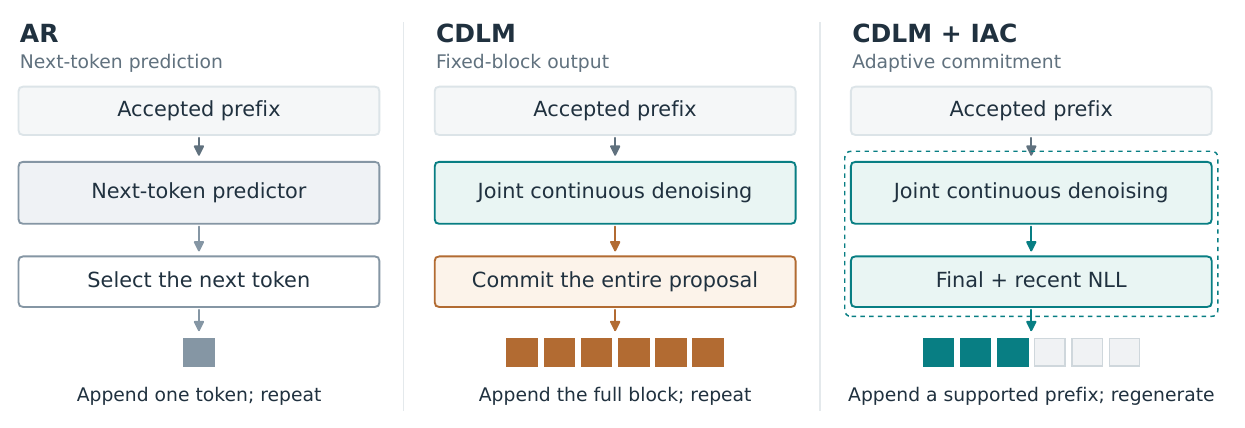}
\caption{\textbf{Decoupling refinement width from commitment length.} AR generation adds one token at a time. Fixed-block \ours{} commits the entire $B$-token block regardless of tail uncertainty. \ours{} + IAC uses the same continuous denoiser and reads terminal and recent-step confidence from its trajectory to commit a confident prefix before regenerating the suffix. Displayed tokens and lengths are schematic.}
\label{fig:paradigms}
\end{figure}

Using a shorter fixed commit stride (as in Sigma, \citealp{yang2026sigma}) cannot adapt to variation across blocks, whereas calling an autoregressive next-token verifier (as in Lafa, \citealp{chavan2026lafa}) makes it unclear whether the diffusion model or the AR verifier is responsible for accuracy.
However, the denoising trajectory $\mathcal P_\theta$ already records both the final token prediction at each position and how consistently the denoiser supported it over recent steps.
We therefore pair \ours{} with \emph{Intrinsic Adaptive Commitment} (IAC), a simple rule that reads terminal and recent-step confidence directly from $\mathcal P_\theta$.
IAC adds no parameters, extra denoiser passes, retries, or NTP verifier calls: it commits the confident leading prefix and regenerates the remaining suffix under the updated context (Figure~\ref{fig:paradigms}).

\subsection{Trajectory-based prefix commitment}
\label{sec:commitment}
For each position $i\in\{1,\ldots,B\}$, IAC takes the final predicted token and evaluates its negative log-likelihood at the last step and averaged over the last five conditional steps:
\begin{align}
 \widehat y_i &= \arg\max_v p_i^{K-1}(v),\\
 n_i &= -\log p_i^{K-1}(\widehat y_i),\\
 \bar n_i^{(5)} &= -\frac{1}{5}\sum_{k=K-5}^{K-1}\log p_i^k(\widehat y_i).
 \label{eq:signals}
\end{align}
Scoring the same final candidate $\widehat y_i$ across the last five steps (rather than each step's own argmax) distinguishes steadily supported tokens from predictions that change late in denoising (Figure~\ref{fig:architecture}(c)).
IAC commits the longest contiguous prefix passing both thresholds:
\begin{equation}
 L=\max\bigl\{\ell\in\{0,\ldots,B\}:\;
 n_i\leq\tau_{\rm final},\ \bar n_i^{(5)}\leq\tau_{\rm mean}\ \forall i\leq\ell\bigr\},
 \label{eq:length}
\end{equation}
with $\tau_{\rm final}=0.02$ and $\tau_{\rm mean}=0.05$, and appends $\widehat y_{1:L}$ to the prefix as in Eq.~\eqref{eq:generator}.
Committing a contiguous prefix keeps the causal encoder's clean prefix intact, matching training directly, while still benefiting from full-block bidirectional refinement over positions $L+1,\ldots,B$ during the preceding $K$ denoising steps.

\subsection{Complete verifier-free inference procedure}
\label{sec:inference}
Given the current accepted prefix, \ours{} draws a fresh Gaussian proposal, resets proposal-local self-conditioning, and runs $K=10$ conditional denoising evaluations on a Karras grid with $\rho=7$~\citep{karras2022elucidating} between its learned noise endpoints (Appendix~\ref{app:guidance}). 
IAC then selects $L$ via Eq.~\eqref{eq:length}; if $L=0$, the decoder emits the first token of the current diffusion proposal so generation always advances without retries. Both tasks share EMA weights ($0.999$), proposal width $B=16$, clean-posterior temperature $T_{\rm clean}=1$, and ungated self-conditioning temperature $T_{\rm SC}=0.5$ (Appendix~\ref{app:sampler}). Every emitted token and commitment decision comes solely from \ours{}'s diffusion head, with zero calls to the auxiliary NTP head.

\section{Results on Intelligence Tasks}
\label{sec:experiments}
Our primary result is that \ours{} with IAC surpasses Qwen-SFT on both HumanEval and GSM8K without AR token verification, meaning no AR/NTP output head checks or accepts token proposals at inference (pretrained AR initialization, causal context encoding, and auxiliary NTP training supervision remain permitted; see Appendix~\ref{app:protocol}). Table~\ref{tab:main} reports the complete six-way controlled comparison under our backbone and data setting (Group~A), alongside published diffusion references across paradigms and model scales (Groups~B--C).

\begin{table}[!t]
\centering
\fontsize{8.5}{10.2}\selectfont
\setlength{\tabcolsep}{3pt}
\renewcommand{\arraystretch}{1.08}
\begin{tabularx}{\textwidth}{@{}l c X c c c@{}}
\toprule
Model & \shortstack{Scale\\(B)} & Generation / configuration & \shortstack{AR token\\verification} & \shortstack{HumanEval\\pass@1 $\uparrow$} & \shortstack{GSM8K\\accuracy $\uparrow$}\\
\midrule
\multicolumn{6}{@{}l}{\textbf{A. Our controlled setting: same Qwen3-0.6B init., training iterations (120k), and SFT data}}\\
\addlinespace[2pt]
Qwen-SFT & 0.6 & AR greedy & n/a & 50.61 & 78.01\\
Lafa (replication) & 0.6 & IAC & No & 28.05 & 71.11\\
Lafa (replication) & 0.6 & Self-spec. & Yes & 36.59 & 72.71\\
\ours{} (ours) & 0.6 & Fixed block, $B=L=16$ & No & 40.24 & 71.95\\
\ours{} + IAC (ours) & 0.6 & Self-spec. & Yes & 51.83 & 78.39\\
\rowcolor{accent!9}
\textbf{\ours{} + IAC (ours)} & \textbf{0.6} & \textbf{Adaptive commitment} & \textbf{No} & \textbf{52.44} & \textbf{78.85}\\
\midrule
\multicolumn{6}{@{}l}{\textbf{B. Published masked diffusion models}}\\
\addlinespace[2pt]
LLaDA-Base \citeyearpar{nie2025llada} & 8 & Masked diffusion & No & 35.4 & 70.3\\
LLaDA-Instruct \citeyearpar{nie2025llada} & 8 & Full-sequence diffusion & No & 49.4 & 69.4\\
LLaDA-Instruct \citeyearpar{nie2025llada} & 8 & Block diffusion, $B=32$ & No & 46.3 & 77.5\\
Dream-Base \citeyearpar{ye2025dream} & 7 & Masked diffusion & No & 57.9 & 77.2\\
Dream-Instruct \citeyearpar{ye2025dream} & 7 & Masked diffusion & No & 55.5 & 81.0\\
\midrule
\multicolumn{6}{@{}l}{\textbf{C. Published continuous diffusion and flow models}}\\
\addlinespace[2pt]
ELF-R-L \citeyearpar{li2026elfreg} & 0.65$^{\dagger}$ & Task-specific checkpoints & No & 22.26 & 55.96\\
CEDR-L \citeyearpar{cheng2026cedr} & 0.64$^{\dagger}$ & Post-NFT & No & 40.98 & 68.97\\
Sigma \citeyearpar{yang2026sigma} & 3 & Continuous, $B=32$ & No & 59.45 & 84.50\\
Sigma \citeyearpar{yang2026sigma} & 8 & Continuous, $B=32$ & No & 61.40 & 89.07\\
Lafa \citeyearpar{chavan2026lafa} & 0.5 & Flow, $B=4$, $K=64$ & No & 32.9 & 29.6\\
Lafa \citeyearpar{chavan2026lafa} & 7 & Flow, $B=4$, $K=64$ & No & 78.7 & 74.6\\
Lafa \citeyearpar{chavan2026lafa} & 0.5 & Self-spec., $B=16$ & Yes & 39.6 & 36.7\\
Lafa \citeyearpar{chavan2026lafa} & 7 & Self-spec., $B=16$ & Yes & 73.8 & 75.0\\
Lafa \citeyearpar{chavan2026lafa} & 8 & Self-spec., $B=4$ & Yes & 79.9 & 77.8\\
\bottomrule
\end{tabularx}
\caption{\textbf{Intelligence-task performance across autoregressive, masked diffusion, and continuous generators.} Scores are percentages. Group~A reports our controlled backbone and data setting (164 HumanEval problems, 1,319 GSM8K problems); exact counts and supplementary fixed-stride Lafa baselines ($L\in\{4,8\}$) appear in Tables~\ref{tab:fixed_lafa}--\ref{tab:self_spec}. Groups~B--C list published reference results under their original protocols. The highlighted row derives every token and commitment decision solely from \ours{}'s diffusion head without AR verification.}
\label{tab:main}
\vspace{3pt}
\begin{minipage}{\textwidth}
\fontsize{8}{9.5}\selectfont
\textit{Scale and protocol.} Scale denotes the nominal model/backbone size; 0.6B identifies our Qwen3 initialization per MoT branch rather than total dual-branch parameter count (Table~\ref{tab:training}). $^{\dagger}$ELF-R and CEDR report denoising-backbone sizes here; additional vocabulary maps and prompt components are excluded. $B$ is block width and $K$ is flow steps. ``No'' concerns inference-time AR verification, not AR initialization or auxiliary training.\par
\textit{Published results.} LLaDA uses arXiv v3 (Tables 1--2 and 8), with four-shot GSM8K; Dream uses v1 (Tables 1--2), with eight-shot GSM8K for Base. ELF-R (v4, Tables 13--14; formerly ELF-REG) and CEDR (v3, Tables 3 and 6) use HumanEval scores without function-name repair. Sigma uses arXiv v2 (Tables 1--2, Sigma-unreg base checkpoints). Training data, prompting, sampling budgets, and checkpoint selection differ across papers; no overall best score is marked.
\end{minipage}
\end{table}

\subsection{\ours{} surpasses AR on both evaluated tasks}
\label{sec:main_result}
Group~A in Table~\ref{tab:main} (and Figure~\ref{fig:scale06b}) presents our main controlled comparison. Qwen-SFT and \ours{} start from the same Qwen3-0.6B initialization and train under the identical Nemotron instruction-data configuration (thinking disabled, 120,000 updates; Table~\ref{tab:training} and Appendix~\ref{app:protocol}), with Qwen-SFT decoded greedily. Using only its continuous denoiser and intrinsic trajectory signals, \ours{} + IAC reaches 52.44\% pass@1 on HumanEval and 78.85\% accuracy on GSM8K, surpassing Qwen-SFT (50.61\% and 78.01\%) by 3 and 11 solved problems, respectively (exact counts in Appendix~\ref{app:fixed_lafa}).

\begin{remark}[Matched training iterations and data budget]
    Although the dual-branch MoT architecture increases trainable capacity over the single-branch AR baseline (1.20B vs.\ 0.44B trainable parameters; Table~\ref{tab:training}), \ours{}, Qwen-SFT, and our Lafa replication share the exact same optimization iterations (120,000 updates) and instruction-data budget (4.87B non-padding tokens), with zero extra updates or data exposure (Section~\ref{sec:training_efficiency} and Appendix~\ref{app:training_budget}).
    % Although dual Qwen3-0.6B-initialized MoT branches increase aggregate trainable capacity over the single-branch AR baseline (1.20B vs.\ 0.44B trainable parameters; Table~\ref{tab:training}), \ours{}, Qwen-SFT, and our Lafa replication train for the \emph{exact same optimization iterations} (120,000 updates) and \emph{exact same data budget}: identical effective batch size (96), max length (798; 4.87B non-padding input tokens), and Nemotron SFT stream, with zero extra iterations or data exposure (Section~\ref{sec:training_efficiency}, Figure~\ref{fig:token_efficiency}, and Appendix~\ref{app:training_budget}).
\end{remark}

\subsection{Disentangling model strength, adaptive commitment, and AR verification}
\label{sec:decoding}
The six controlled rows in Table~\ref{tab:main} Group~A (with full solved counts and fixed-stride Lafa baselines in Appendix~\ref{app:fixed_lafa}) separate the effects of the continuous denoiser, IAC, and AR verification:
\begin{itemize}
    \item \emph{Denoising model strength.} Applying the exact same IAC rule to our matched Lafa replication trails far behind on both benchmarks. By contrast, even fixed-block \ours{} without IAC ($B=L=16$) already outperforms every Lafa variant on HumanEval, including AR-verified Lafa self-speculation. Adaptive commitment alone cannot make a weak continuous generator competitive.
    \item \emph{Adaptive commitment.} Replacing fixed 16-token commitment with IAC improves the same \ours{} checkpoint by $+12.2$ points on HumanEval and $+6.9$ points on GSM8K, moving \ours{} past Qwen-SFT without adding parameters, denoiser forwards, or an AR verifier.
    \item \emph{Effect of AR verification.} Adding AR self-speculation on top of \ours{} + IAC solves slightly fewer problems on both tasks than verifier-free \ours{} + IAC. By contrast, Lafa relies heavily on self-speculation to improve over IAC.
\end{itemize}
Thus, \ours{}'s architecture and training provide the underlying capability, IAC removes fixed-length truncation, and the best accuracy comes directly from the diffusion head without NTP verification.

\subsection{Position among published diffusion models}
\label{sec:lafa_comparison}
Groups~B and~C in Table~\ref{tab:main} (and Figure~\ref{fig:scale06b}) place this controlled result in the broader diffusion literature. At comparable nominal backbone scales (0.5B--0.65B), verifier-free \ours{} + IAC leads published continuous baselines (ELF-R-L, CEDR-L, and Lafa-0.5B, with or without self-speculation) by roughly 11--30 points on HumanEval and 10--49 points on GSM8K. Despite initializing from a 0.6B backbone, it also surpasses published 8B LLaDA-Instruct on both tasks and exceeds 7B--8B Lafa on GSM8K. Because published papers differ in pretraining, instruction data, aggregate capacity, prompting, and evaluation protocols, Group~A remains our primary controlled comparison.

\subsection{Training data and iteration efficiency}
\label{sec:training_efficiency}
\begin{figure}[!t]
    \centering
    \includegraphics[width=\textwidth]{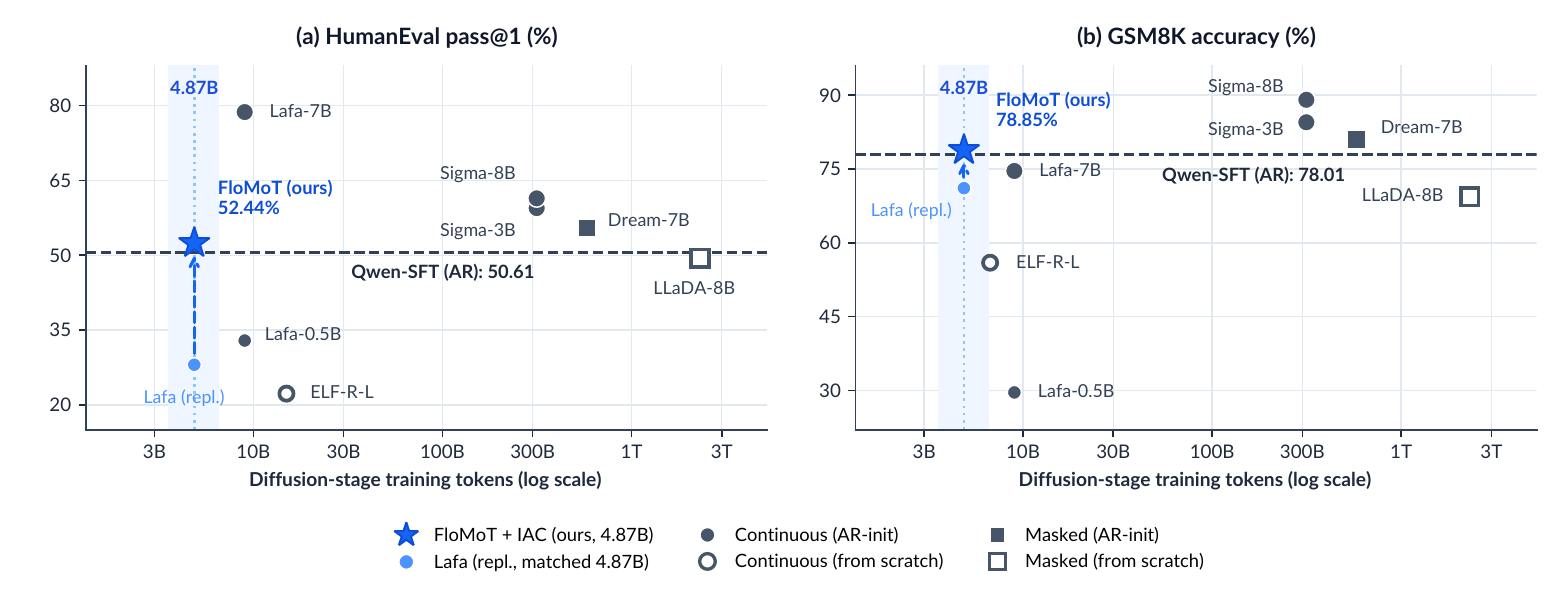}
    \caption{\textbf{Accuracy versus diffusion-stage training tokens (log scale).} All diffusion points report verifier-free decoding from Table~\ref{tab:main} and Appendix Table~\ref{tab:training_budget}; horizontal dashed lines show our matched Qwen-SFT (AR) baseline. The shaded blue strip marks our controlled budget (\textbf{4.87B} exact cumulative non-padding input tokens), and the vertical blue dashed arrow highlights \ours{} + IAC's gain over our matched-budget Lafa replication. Marker shapes separate continuous (circles/star) from masked (squares) diffusion, solid vs.\ open markers distinguish AR-initialized adaptation from scratch-trained diffusion, and marker size reflects nominal backbone scale (0.5B--0.65B vs.\ 3B--8B). ELF-R-L is plotted at its per-task non-padding budgets (14.96B Code, 6.70B GSM8K; 21.65B combined); LLaDA-8B shows canonical full-sequence Instruct decoding (block-32 reaches 46.3\% / 77.5\%); CEDR-L reports per-task epochs and RL updates rather than token totals and is detailed in Appendix Table~\ref{tab:training_budget}.}
    \label{fig:token_efficiency}
\end{figure}

Because \ours{} uses two Qwen3-0.6B-initialized branches rather than one, we verify that its gains do not stem from extra optimization steps or data exposure, and compare its training budget against prior diffusion language models. Figure~\ref{fig:token_efficiency} plots accuracy against diffusion-stage training tokens on a logarithmic scale; per-paper training stages, batch sizes, update counts, token budgets, and reported GPU-hours appear in Appendix~\ref{app:training_budget} (Table~\ref{tab:training_budget}).

\paragraph{Matched iterations and data in Group~A.}
Qwen-SFT, our Lafa replication, and \ours{} share the exact same schedule and data stream: 120,000 updates at effective batch size 96 on the identical Nemotron thinking-off SFT configuration (max length 798; 11.52M sequences). Exact checkpoint counters record \textbf{4.87B} cumulative non-padding input tokens (prompt plus response, excluding padding; 3.72B NTP-supervised and 3.80B denoising-supervised tokens, well below the 9.19B max-length slot ceiling; Appendix Tables~\ref{tab:training}--\ref{tab:training_budget}). While \ours{} performs additional per-step computation for its dual-branch denoiser and embedding loss, it uses \emph{zero extra optimizer updates} and \emph{zero extra training data}, yet outperforms both Qwen-SFT and our matched Lafa replication under this identical budget (vertical blue arrow in Figure~\ref{fig:token_efficiency}).

\paragraph{Comparison with published diffusion budgets.}
Among the published diffusion models in Figure~\ref{fig:token_efficiency} and Appendix Table~\ref{tab:training_budget}, \ours{}'s 4.87B-token single-stage SFT run is the smallest training budget evaluated. Relative to compact continuous models trained from scratch per task, one unified \ours{} checkpoint uses $4.4\times$ fewer non-padding tokens than ELF-R-L's two task-specific checkpoints combined (under the same prompt-plus-response non-padding accounting) and avoids CEDR-L's multi-stage pipelines and RL updates, while outperforming both. Compared with direct SFT flow adaptation in Lafa, \ours{} uses nearly $2\times$ fewer tokens than Lafa's 5-epoch SFT run while far exceeding Lafa-0.5B and surpassing 7B Lafa on GSM8K. Finally, by skipping diffusion continued pretraining altogether, \ours{} uses over $60\times$ fewer diffusion-stage tokens than Sigma, over $115\times$ fewer than Dream, and over $470\times$ fewer than LLaDA, while already exceeding 8B LLaDA-Instruct on both tasks and approaching 7B Dream-Instruct. Although published models differ in prior AR pretraining, backbone size, and datasets, dual-branch adaptation reaches competitive continuous-diffusion accuracy within a single 4.87B-token SFT run.

\subsection{Sampler sensitivity in continuous denoising}
\label{sec:sampler_sensitivity}
To see which sampler choices matter most before adaptive commitment, Appendix~\ref{app:inference_search} runs a 62-configuration HumanEval sweep on the frozen 120k checkpoint under fixed 16-token commitment (Tables~\ref{tab:search_all}--\ref{tab:search_clean}). Self-conditioning temperature $T_{\rm SC}$ has by far the largest effect: lowering $T_{\rm SC}$ from $1.0$ to $0.25$ more than doubles HumanEval pass@1 across guidance scales, showing that sharp cross-step posterior feedback is critical for coherent denoising. Prefix guidance scale $w$ and the zero-cost posterior secant switch ($S\in\{0,1\}$) have modest impact once $T_{\rm SC}$ is sharpened, while clean-posterior temperature $T_{\rm clean}$ works best around $0.75$--$1.25$ before degrading at higher values.

\section{Scaling Block Width: Parallel Efficiency Potential at \texorpdfstring{$B=64$}{B=64}}
\label{sec:efficiency_potential}
\label{sec:dynamic_analysis}
Section~\ref{sec:experiments} evaluates standalone verifier-free generation at $B=16$.
Here we test how many consecutive tokens \ours{} can draft coherently at a wider block width ($B=64$), using its retained causal NTP head as a standard speculative-decoding verifier~\citep{leviathan2023speculative}.
This directly measures the parallel drafting potential of a strong continuous denoiser without training a separate draft model or distillation objective.

\subsection{Block-64 self-speculation and single-token internal repair}
\label{sec:b64_setup}
To probe long-horizon token-level coherence, we scale both training and inference block width to $B=64$ under the same Qwen3-0.6B dual-branch training recipe (120,000 updates, EMA-0.999 weights) and draft each 64-token block using 10 unguided Karras ($\rho=7$) denoising evaluations ($w=1$, $S=0$, no distillation; full protocol in Appendix~\ref{app:b64_spec}).
We evaluate two verification regimes using \ours{}'s retained causal prefix NTP head:
\begin{enumerate}
    \item \emph{Strict greedy verification}, which accepts the longest draft prefix matching greedy predictions of \ours{}'s jointly trained causal NTP head and reproduces its exact greedy trajectory.
    \item \emph{Top-$p$ nucleus verification with single-token internal repair}, which accepts draft tokens in the NTP nucleus set $S_p(P_i)$ ($p\in\{0.5,0.6\}$) and, upon the first interior rejection ($j>1$), samples a single replacement token from the renormalized NTP nucleus without re-running denoising and re-verifies the remaining original draft suffix once.
\end{enumerate}
Following the bonus-free convention of \citet{yang2026sigma}, we report pooled mean acceptance length $\mathrm{AL}=\sum A/\sum R$ (original draft tokens accepted per proposal, excluding replacement, first-position fallback, and bonus tokens).
Table~\ref{tab:spec_potential} (and Figure~\ref{fig:headline_results}) compares \ours{} ($B=64$) against representative autoregressive speculative drafters~\citep{cai2024medusa,li2024eagle2,li2025eagle3}, parallel and block-diffusion drafters~\citep{chen2026dflash,zhang2026dspine}, and self-speculative continuous diffusion or flow models~\citep{chavan2026lafa,yang2026sigma}; the complete five-configuration ablation and paired bootstrap analysis appear in Appendix~\ref{app:b64_spec}.

\begin{table}[!t]
\centering
\fontsize{8.5}{10.0}\selectfont
\setlength{\tabcolsep}{3.5pt}
\renewcommand{\arraystretch}{1.05}
\begin{tabularx}{\textwidth}{@{}l X l c c c@{}}
\toprule
Method & Draft paradigm & Target / backbone & \shortstack{Draft\\width ($B$)} & \shortstack{HumanEval\\$\tau$ / AL $\uparrow$} & \shortstack{GSM8K\\$\tau$ / AL $\uparrow$}\\
\midrule
\multicolumn{6}{@{}l}{\textbf{A. Autoregressive speculative drafters}}\\
\addlinespace[2pt]
Medusa \citeyearpar{cai2024medusa} & Multi-head tree & Vicuna-13B & 64$^{*}$ & 2.78 & 2.64\\
EAGLE-2 \citeyearpar{li2024eagle2} & Dynamic draft tree & LLaMA-3.1-8B & 60$^{*}$ & 4.71 & 4.24\\
EAGLE-3 \citeyearpar{li2025eagle3} & Training-time test tree & Qwen3-8B & 60$^{*}$ & 3.65 & 3.71\\
EAGLE-3 \citeyearpar{li2025eagle3} & Training-time test tree & LLaMA-3.1-8B & 60$^{*}$ & 6.74 & 6.23\\
\midrule
\multicolumn{6}{@{}l}{\textbf{B. Parallel, diffusion, and flow speculative drafters}}\\
\addlinespace[2pt]
DFlash \citeyearpar{chen2026dflash} & Masked block diffusion & Qwen3-4B & 16 & 6.64 & 6.53\\
DFlash \citeyearpar{chen2026dflash} & Masked block diffusion & Qwen3-8B & 16 & 6.50 & 6.54\\
DSpine$^{\dagger}$ \citeyearpar{zhang2026dspine} & Causal-injected parallel & Qwen3-4B & 16 & 4.79 & 5.53\\
DSpine$^{\dagger}$ \citeyearpar{zhang2026dspine} & Causal-injected parallel & Qwen3-8B & 16 & 4.94 & 5.67\\
Lafa (self-spec.) \citeyearpar{chavan2026lafa} & Continuous flow & Qwen2.5-0.5B & 16 & 3.3\phantom{0} & 3.6\phantom{0}\\
Lafa (self-spec.) \citeyearpar{chavan2026lafa} & Continuous flow & Qwen2.5-7B & 16 & 5.4\phantom{0} & 5.8\phantom{0}\\
Sigma-distill-3B$^{\S}$ \citeyearpar{yang2026sigma} & Continuous diff.\ (self-spec.) & Sigma-3B & 32 & 5.90 & 9.21\\
Sigma-distill-spec-3B$^{\S}$ \citeyearpar{yang2026sigma} & Continuous diff.\ (self-spec.) & Sigma-3B & 32 & 6.25 & 9.68\\
Sigma-distill-8B$^{\S}$ \citeyearpar{yang2026sigma} & Continuous diff.\ (self-spec.) & Sigma-8B & 32 & 7.12 & 10.75\\
Sigma-distill-spec-8B$^{\S}$ \citeyearpar{yang2026sigma} & Continuous diff.\ (self-spec.) & Sigma-8B & 32 & 7.33 & 11.68\\
\midrule
\rowcolor{accent!9}
\textbf{\ours{} (ours, greedy)}$^{\S}$ & \textbf{Continuous diff.\ (self-spec.)} & \textbf{Qwen3-0.6B (init.)} & \textbf{64} & \textbf{15.97} & \textbf{13.98}\\
\rowcolor{accent!9}
\textbf{\ours{} (ours, Top-$p$ 0.6 + repair)}$^{\S\ddagger}$ & \textbf{Continuous diff.\ (self-spec.)} & \textbf{Qwen3-0.6B (init.)} & \textbf{64} & \textbf{28.33} & \textbf{25.78}\\
\bottomrule
\end{tabularx}
\caption{\textbf{Mean acceptance length under speculative verification on HumanEval and GSM8K.} Published reference numbers are taken at temperature 0 under each paper's official greedy protocol. \ours{} ($B=64$) uses 10 unguided Karras ($\rho=7$) denoising evaluations (no distillation) to probe long-horizon parallelism potential rather than current wall-clock speedup; full five-configuration accuracy and repair ablations appear in Appendix~\ref{app:b64_spec}.}
\label{tab:spec_potential}
\vspace{3pt}
\begin{minipage}{\textwidth}
\fontsize{8}{9.5}\selectfont
\textit{Protocol notes.} $^{*}$Medusa, EAGLE-2, and EAGLE-3 use tree-structured drafts (total candidate nodes listed under $B$). Medusa and LLaMA-3.1-8B EAGLE-2/3 numbers are from \citet{li2025eagle3} (Table~1); Qwen3-8B EAGLE-3 and DFlash numbers are from \citet{chen2026dflash} (Table~1, thinking disabled). $^{\dagger}$DSpine \citep{zhang2026dspine} (Table~1, thinking disabled) retrains all drafters on ShareGPT, where DFlash achieves 3.77/4.16 on Qwen3-4B and 3.92/4.25 on Qwen3-8B (HumanEval/GSM8K). Lafa \citep{chavan2026lafa} (Table~7) reports committed tokens per fused verify-and-redraft pass (TPF). $^{\S}$Sigma \citep{yang2026sigma} (v2, Table~22) and \ours{} report accepted draft tokens per proposal ($\mathrm{AL}$), excluding bonus, fallback, and repair tokens (committed tokens per round is $\mathrm{AL}+1$ for Sigma and 29.03/26.57 for \ours{} Top-$p$ 0.6 + repair). $^{\ddagger}$Top-$p$ nucleus verification with up to one internal NTP repair relaxes exact distribution preservation (unlike greedy verification) and averages 1.63/1.70 NTP passes per round on HumanEval/GSM8K while maintaining task accuracy within bootstrap noise (Tables~\ref{tab:b64_full}--\ref{tab:b64_repair}). \ours{} uses dual-branch initialization from Qwen3-0.6B (Table~\ref{tab:training}).
\end{minipage}
\vspace{-6pt}
\end{table}

\subsection{Long-horizon acceptance length and repair dynamics}
\label{sec:b64_results}
Even under \emph{strict greedy verification}, \ours{} ($B=64$) averages 15.97 accepted draft tokens per proposal on HumanEval and 13.98 on GSM8K (Table~\ref{tab:spec_potential} and Figure~\ref{fig:headline_results}). This more than doubles autoregressive tree drafters and masked/parallel drafters such as DFlash and DSpine, and outperforms distilled, acceptance-trained 8B Sigma under the same bonus-free $\mathrm{AL}$ definition.

Relaxing verification to Top-$p$ nucleus membership with a single internal repair shows that much of the 64-token draft remains coherent past the first rejection. Across $p\in\{0.5,0.6\}$, single-token repair raises $\mathrm{AL}$ by 33--46\% over un-repaired Top-$p$ verification, reaching 28.33 on HumanEval and 25.78 on GSM8K at $p=0.6$ (full five-configuration sweep in Appendix~\ref{app:b64_spec}). Direct same-proposal suffix recovery accounts for only $\sim$2--3 tokens per round; accepting the repaired token shifts subsequent proposal boundaries and contexts, producing the full $\sim$7-token $\mathrm{AL}$ gain (Table~\ref{tab:b64_repair}). Across all repaired settings, task accuracy remains stable within 95\% paired bootstrap confidence intervals (Tables~\ref{tab:b64_full}--\ref{tab:b64_repair}).

\paragraph{Interpretation and scope.}
Because Top-$p$ verification with internal repair relaxes exact distribution preservation (unlike strict greedy verification) and averages 1.6--1.7 NTP verification passes per round alongside 10 denoising evaluations, we view these results as \emph{parallel efficiency potential} rather than current wall-clock speedup. Even before any distillation, accepting 14--28 draft tokens per 10-step proposal already exceeds one accepted token per denoising forward, showing that continuous diffusion preserves coherence over wide horizons and leaves clear room for speedup once combined with few-step or one-step distillation (Section~\ref{sec:discussion}).

\section{Related Work}
\label{sec:related}

\paragraph{Diffusion language models on intelligence tasks.}
Following the progress of diffusion models over GANs in image generation~\citep{dhariwal2021diffusion}, a central question for diffusion language models is whether they can outperform autoregressive (AR) models on reasoning and coding tasks. Discrete and masked diffusion models such as SEDD, MDLM, LLaDA, and Dream~\citep{lou2023sedd,sahoo2024mdlm,nie2025llada,ye2025dream} provide discrete alternatives to next-token generation, including data-constrained regimes where masked diffusion outperforms AR modeling~\citep{prabhudesai2025diffusion}. Continuous diffusion began with embedding-space denoising and self-conditioning~\citep{li2022diffusionlm,strudel2022sed} and progressed through likelihood, flow, and scaling designs in Plaid, LangFlow, RePlaid, and LangDiT~\citep{gulrajani2023plaid,chen2026langflow,yang2026replaid,luo2026langdit}. Most closely related to our work, Sigma, ELF-R, CEDR, and Lafa evaluate continuous diffusion or flow models on code generation and mathematical reasoning~\citep{yang2026sigma,li2026elfreg,cheng2026cedr,chavan2026lafa}. However, at compact scales these models either trail matched AR baselines or rely on inference-time AR verification to correct drafts. Our controlled comparison in Section~\ref{sec:experiments} directly tests whether a continuous denoiser can beat a matched AR model on its own without AR verification.

\paragraph{Speculative decoding and parallel drafting.}
Speculative decoding~\citep{leviathan2023speculative} accelerates lossless AR inference by verifying multi-token drafts from tree-based drafters such as Medusa and the EAGLE family~\citep{cai2024medusa,li2024eagle2,li2025eagle3}. More recent parallel drafters (including DFlash, DSpine, Lafa, and Sigma) draft entire blocks using masked block diffusion, causal-injected parallel heads, or continuous diffusion and flow self-speculation~\citep{chen2026dflash,zhang2026dspine,chavan2026lafa,yang2026sigma}. Because standalone task solving and AR-verified drafting answer distinct questions, Section~\ref{sec:experiments} evaluates \ours{} strictly without AR verification, whereas Section~\ref{sec:efficiency_potential} uses the retained causal NTP head at $B=64$ to measure long-horizon acceptance length under the standard speculative-decoding metric.

\paragraph{Dual-branch architectures and confidence-guided decoding.}
Mixture-of-Transformers~\citep{liang2025mot} decouples Transformer parameters across modalities while coupling them through shared attention; \ours{} adapts this design to separate clean discrete prefixes from noisy continuous proposals (Section~\ref{sec:architecture}). On the decoding side, Fast-dLLM, Stability-Weighted Decoding, and LESS use model-internal confidence and stability to guide parallel token emission~\citep{wu2025fastdllm,wu2026swd,mohamed2026less}, while block diffusion, CAL, and Sigma study multi-block generation, adaptive infilling length, and shorter fixed commit strides~\citep{arriola2025block,liu2026cal,yang2026sigma}. IAC (Section~\ref{sec:iac}) applies a simple verifier-free prefix commitment rule directly to continuous denoising trajectories.

\section{Discussion}
\label{sec:discussion}

This paper asks whether a continuous diffusion language model can outperform comparable autoregressive models on intelligence tasks without NTP verification, using only its own denoiser and intrinsic trajectory signals.
Starting from the same pretrained Qwen3-0.6B checkpoint and instruction-tuning data, we developed \ours{}, a dual-branch Flow Mixture-of-Transformers trained with joint token cross-entropy and embedding reconstruction, paired with Intrinsic Adaptive Commitment (IAC) to avoid fixed-block truncation without an AR verifier.

Generating every token and commitment decision directly from its diffusion head, \ours{} + IAC surpasses both the matched Qwen-SFT baseline and its own AR-verified self-speculative variant on HumanEval and GSM8K under the same iteration and data budget (Table~\ref{tab:main}, Figure~\ref{fig:token_efficiency}).
In addition, training a CDLM strong enough to beat AR on its own produces long multi-token drafts: at $B=64$ with 10-step Karras denoising, \ours{} exceeds prior speculative drafters under strict greedy NTP verification and extends further with Top-$p$ single-token repair (Table~\ref{tab:spec_potential}).
The limited scope of our evaluation and the cost of multi-step denoising point to two main directions for future work.

\paragraph{Scaling continuous diffusion beyond 0.6B.}
This study evaluates a single Qwen3-0.6B initialization on HumanEval and GSM8K, where separating the prefix and denoising branches gives \ours{} more total parameters than the single-branch AR baseline (Table~\ref{tab:training}). Scaling \ours{} to larger backbones, broader coding and reasoning benchmarks, and parameter-matched comparisons is an important next step for testing how continuous diffusion scales relative to AR models.

\paragraph{Few-step and one-step continuous diffusion.}
Our focus here is on multi-step accuracy and long-horizon parallel acceptance on intelligence tasks, leaving wall-clock speed optimization to future work. Given the 14--28-token acceptance horizon already achieved per 10-step proposal at $B=64$ (Section~\ref{sec:efficiency_potential}), compressing multi-step \ours{} to few-step or one-step generation via diffusion distillation offers a direct path to matching this accuracy with faster inference than AR models.

\label{main-text-end}

\clearpage
{\small
\setlength{\bibsep}{4pt plus 1pt minus 1pt}
\bibliographystyle{plainnat}
\bibliography{references}
}
\clearpage
\appendix
\section{Model and Sampler Specification}
\label{app:implementation}
The following details specify the \ours{} architecture, training recipe, primary decoder settings, supplementary inference sweep, and block-64 self-speculative probe. Primary results appear in Tables~\ref{tab:main}, \ref{tab:spec_potential}, \ref{tab:fixed_lafa}, and~\ref{tab:self_spec}; the 62-run inference sweep is reported in Appendix~\ref{app:inference_search}, and the block-64 verification and repair study appears in Appendix~\ref{app:b64_spec}.
\subsection{Conditional block denoising}
Let $c$ denote a prompt and accepted continuation, and let $y=(y_1,\ldots,y_B)$ be the next block of tokens, with maximum block size $B=16$. The model is causal across accepted blocks and bidirectional within the current noisy block. Adaptive commitment can advance the accepted prefix by fewer than $B$ tokens, after which a fresh proposal is generated from the updated prefix.

We use a trainable diffusion codebook $E\in\mathbb{R}^{V\times d}$ with normalized rows,
\begin{equation}
 E_v=\sqrt{d}\,\frac{\widetilde E_v}{\|\widetilde E_v\|_2},
 \qquad d=1024,\quad V=151936.
\end{equation}
The diffusion codebook is separate from the original causal input embedding. For a block with noise parameter $\gamma$, the variance-preserving corruption is
\begin{equation}
 z_i=\alpha(\gamma)E_{y_i}+\sigma(\gamma)\epsilon_i,
 \qquad \epsilon_i\sim\mathcal N(0,I),
 \quad \alpha(\gamma)=\sqrt{\sigmoid(-\gamma)},\quad
 \sigma(\gamma)=\sqrt{\sigmoid(\gamma)}.
 \label{eq:vp}
\end{equation}
Thus $\gamma$ is a negative log signal-to-noise ratio: larger values correspond to noisier states. The network-time coordinate is $t(\gamma)=\sigmoid(\gamma/2)$. A denoiser produces vocabulary logits $\ell_\theta(z,c,\gamma,s)$, where $s$ is an optional self-conditioning signal. Its posterior mean in the codebook provides a continuous clean-state estimate. This classification-based parameterization follows the embedding-space denoising perspective used in continuous language modeling \citep{chen2026langflow} and the broader flow-matching framework \citep{lipman2022flow}.

Each training example contains multiple answer blocks. We draw a separate $\gamma_b$ for each block, shared by its token positions. Quantiles are stratified across the microbatch, with an independent random shift for each block column, and transformed by a learned Gumbel proposal. Both ordinary time conditioning and noise-dependent attention receive the current block's $\gamma_b$.

\subsection{Specialized clean and noisy processing}
\label{app:architecture}
Figure~\ref{fig:architecture} summarizes the MoT-style specialization described in Section~\ref{sec:architecture}. The causal prefix branch and diffusion branch have independent attention projections, feed-forward networks, and normalization parameters, initialized from the pretrained model. The causal branch supplies clean prefix keys and values. Noisy queries can attend to the legal clean prefix and bidirectionally to noisy positions in their own block. They cannot access future clean answer tokens. The diffusion loss backpropagates through the clean key/value bridge, so the prefix encoder participates in both prefix modeling and denoising.

The original causal embedding and tied output head remain frozen. The diffusion branch has its own normalized input codebook and trainable output projection. This separation allows the denoising representation to adapt without requiring the original causal vocabulary head to serve both objectives.

We modify the diffusion transformer with three complementary mechanisms. \emph{Headwise output gating} scales each attention head before the output projection:
\begin{equation}
 g_{\ell,h}(u)=2\sigmoid\!\left([W^{g}_{\ell}\RMS(u)+b^{g}_{\ell}]_h\right),
 \qquad o_{\ell,h}\leftarrow g_{\ell,h}(u)\,o_{\ell,h}.
\end{equation}
The gate reads the normalized diffusion attention input. Zero-initialized gate weights and biases give $g_{\ell,h}=1$ initially.

\emph{Noise-conditioned head temperatures} change attention concentration as a function of the current block's noise:
\begin{equation}
 T_{\ell,h}(\gamma_b)=\exp\!\left(\operatorname{clip}
 ([W^T_\ell\phi(\gamma_b)+b^T_\ell]_h,-\log 2,\log 2)\right),
 \qquad q_{\ell,h}\leftarrow q_{\ell,h}/T_{\ell,h}(\gamma_b).
\end{equation}
Here $\phi$ is a Fourier-feature conditioner followed by a small multilayer network. Temperature heads start at $T_{\ell,h}=1$. The clean causal queries retain their original attention computation.

\emph{Two-stream residual routing} maintains two diffusion residual streams. Each attention or feed-forward sublayer reads a dynamically weighted combination of the streams and writes its output back through learned routes. The routing matrices are identity-centered with bounded $0.1\tanh(\cdot)$ residual adjustments. Small opposite offsets distinguish the initial streams; the final readout averages them before the diffusion final norm. Stream state is local to one forward call.

\subsection{Anchoring and dynamic self-conditioning}
\label{app:anchoring}
Let $a_b$ be the normalized codebook embedding of the last legal clean token before block $b$. Before self-conditioning, the denoiser's input carrier is
\begin{equation}
 u_i=(1-t_b)z_i+t_b a_b,\qquad t_b=\sigmoid(\gamma_b/2).
 \label{eq:anchor}
\end{equation}
This anchor is a network-input transformation. The solver continues to maintain the variance-preserving state $z$, and does not integrate the anchored carrier $u$.

Training self-conditioning is enabled with probability $0.75$, using one rank-synchronized draw per microbatch. When enabled, a no-gradient preliminary denoiser pass uses the same noisy state and noise levels as the main pass. Its posterior $p_i$ gives the detached confidence-gated signal
\begin{equation}
 s_i=\sg\!\left[\left(1-\frac{H(p_i)}{\log V}\right)_{[0,1]}p_i E\right].
\end{equation}
Rather than injecting $s_i$ through a fixed static projection, \ours{} dynamically modulates the self-conditioning feedback into the denoiser's input representation to adapt flexibly to the block's evolving state and conditioning context.

During sampling, each branch reuses its own previous denoiser posterior as self-conditioning, resets that state at every new proposal, and omits the training confidence gate. The sampler therefore needs no additional preliminary pass. Appendix~\ref{app:guidance} distinguishes the temperature used for this feedback from the temperature used by the solver.

\subsection{Training objective and averaged weights}
The network objective combines answer-only shifted next-token cross-entropy, denoising token cross-entropy, and embedding reconstruction:
\begin{equation}
 \mathcal L_{\rm network}=\mathcal L_{\rm D}+\mathcal L_{\rm NTP}+\lambda\mathcal L_{\rm emb},
 \qquad
 \mathcal L_{\rm D}=\frac{1}{|\mathcal V|}\sum_{i\in\mathcal V}
 \CE\bigl(\ell_\theta(z,c,\gamma,s)_i,y_i\bigr),
 \label{eq:objective}
\end{equation}
Here $\mathcal V$ contains valid answer positions, including the supervised EOS tail. Both CE terms have weight one. With $E$ the current online codebook, whose rows have norm $\sqrt d$, the reconstruction term is
\begin{equation}
 \mathcal L_{\rm emb}=\frac{1}{|\mathcal V|d}
 \sum_{i\in\mathcal V}\left\|
 \softmax(\ell_i)\sg(E)-\sg(E_{y_i})\right\|_2^2.
 \label{eq:embedding_mse}
\end{equation}
The softmax uses the full vocabulary at temperature one. We average over hidden dimensions and then valid tokens, using the same mask as denoising CE. Softmax, embedding multiplication, squared error, and reduction use FP32. In our implementation, we set $\lambda=0.3$ constantly from the first update, with neither warmup nor time-dependent weighting.

The codebook is trainable but receives CE gradients only. Stop-gradients on the projection table and targets remove direct reconstruction gradients; an independent codebook proxy and an exact CE vector--Jacobian product also block indirect reconstruction gradients through the noisy input and predecessor anchor. The denoising network, self-conditioning projections, attention gates, residual routing, noise-conditioned temperatures, and clean-key/value bridge receive CE and reconstruction gradients. The causal input embedding and tied head remain frozen.

The full training objective also includes $\mathcal L_{\rm schedule}$, optimized separately. Its entropy-matching target is detached blockwise denoising CE, weighted by valid-token counts within each example; it excludes both reconstruction and NTP losses. Network gradients do not flow through sampled $\gamma$, and the schedule objective does not update the denoiser.

We maintain FP32 exponential moving averages with decay $0.99$ and $0.999$, starting at the first successful optimizer update. The averages cover trainable network parameters, including the diffusion codebook and clean-prefix branch, and exclude the learned proposal and frozen parameters. Online and averaged variants therefore use the same current learned proposal. The recorded evaluation configuration uses decay $0.999$.

\subsection{Guided continuous generation}
\label{app:guidance}
For each proposal we initialize $z_0$ with Gaussian noise and evaluate a descending Karras grid with $\rho=7$ \citep{karras2022elucidating}. The grid is constructed in the noise-to-signal coordinate $\bar\sigma=\sigma(\gamma)/\alpha(\gamma)=\exp(\gamma/2)$:
\begin{equation}
 \bar\sigma_k=\left[\bar\sigma_{\max}^{1/\rho}
 +\frac{k}{K-1}\left(\bar\sigma_{\min}^{1/\rho}-\bar\sigma_{\max}^{1/\rho}\right)\right]^\rho,
 \qquad \gamma_k=2\log\bar\sigma_k,\quad k=0,\ldots,K-1.
 \label{eq:karras_grid}
\end{equation}
Here $\bar\sigma$ is the noise scale of the normalized state $z/\alpha$, distinct from the variance-preserving coefficient $\sigma(\gamma)$. We use $K=10$ conditional evaluations and nine state transitions, with checkpoint-native endpoints $\gamma_{\max}=20.9067192078$ and $\gamma_{\min}=2.9561402798$. The final conditional distribution is read at the last finite grid point; no zero-noise endpoint is appended. When prefix guidance is active, each nonterminal point additionally evaluates a prefix-dropped branch that hides clean-prefix keys and disables the predecessor anchor. Both branches share the noisy state and noise level but maintain separate self-conditioning histories.

From conditional and prefix-dropped logits, we compute
\begin{align}
 \mu_k^c&=\softmax(\ell_k^c/T_{\rm clean})E,&
 \mu_k^u&=\softmax(\ell_k^u/T_{\rm clean})E,\\
 m_k&=\mu_k^u+w(\mu_k^c-\mu_k^u),&
 s_{k+1}^{b}&=\sg[\softmax(\ell_k^b/T_{\rm SC})E],\quad b\in\{c,u\}.
 \label{eq:guidance}
\end{align}
Guidance acts on expected clean embeddings. Each self-conditioning history remains an unguided posterior from its own branch. The primary reported settings use $T_{\rm clean}=1$ and $T_{\rm SC}=0.5$, with no inference confidence gate. The inference sweep in Appendix~\ref{app:inference_search} further explores $T_{\rm clean}$, $T_{\rm SC}$, and guidance weights $w\in\{1,2,3,4,5,6\}$.

The decoder supports an optional grid-dependent posterior secant correction. Let $S\in\{0,1\}$ denote its off/on switch, $\lambda_k=-\gamma_k/2$, and $h_k=\lambda_{k+1}-\lambda_k$. The clean estimate passed to the state update is
\begin{equation}
 \widetilde m_0=m_0,\qquad
 \widetilde m_k=m_k+S\frac{h_k}{2h_{k-1}}(m_k-m_{k-1}),\quad 1\leq k\leq K-2.
 \label{eq:secant}
\end{equation}
The additional lead parameter is zero. For $S=1$, effective secant coefficients are computed from the actual grid; $S=0$ removes this correction. This switch adds no model evaluations and is not an additional-forward Heun corrector. Both choices are evaluated in the search. The native Euler--EDM state update, in normalized coordinates, is
\begin{equation}
 z_{k+1}=\alpha(\gamma_{k+1})\left[
 r_k\frac{z_k}{\alpha(\gamma_k)}+(1-r_k)\widetilde m_k\right],
 \qquad r_k=\exp\!\left(\frac{\gamma_{k+1}-\gamma_k}{2}\right).
 \label{eq:solver}
\end{equation}
The score-temperature setting is one and stochastic churn is disabled. Terminal tokens are read by argmax from the final \emph{conditional raw logits}. With a prefix-dropped evaluation at each nonterminal step, the schedule uses $2K-1=19$ denoiser evaluations per proposal; conditional evaluations alone total $K=10$.

\section{Reproducibility Details}
\subsection{Training configuration}
\begin{table}[H]
\centering
\fontsize{8.5}{10.0}\selectfont
\renewcommand{\arraystretch}{0.96}
\begin{tabular}{lll}
\toprule
Setting & AR baseline & \ours{} \\
\midrule
Initialization & Qwen3-0.6B & Qwen3-0.6B copies \\
Depth / hidden / FFN & 28 / 1,024 / 3,072 & Same per branch \\
Q heads / KV heads / head width & 16 / 8 / 128 & Same per branch \\
Training data configuration & Nemotron, thinking disabled & Same configuration \\
Checkpoint update & 120,000 & 120,000 \\
Maximum training length & 798 & 798 \\
Effective batch size & 96 & 96 \\
Cumulative non-padding input tokens & 4.866B & 4.866B \\
Effective supervised tokens (NTP / denoising) & 3.716B / --- & 3.716B / 3.802B \\
Trainable parameters & 440,467,456 & 1,204,079,427 \\
Causal branch learning rate & $10^{-5}$ & $10^{-5}$ \\
Denoising branch learning rate & --- & $10^{-4}$ \\
Model learning-rate warmup & 500 updates & 500 updates \\
Network objectives & AR CE & AR CE + denoising CE + $0.3\mathcal L_{\rm emb}$ \\
Original embedding / tied head & Frozen & Frozen \\
Evaluation weights & Online & EMA .999 \\
\bottomrule
\end{tabular}
\caption{Training configuration and parameter counts. Qwen3-0.6B denotes the initialization scale of each branch, not the aggregate \ours{} capacity. Trainable counts exclude the frozen causal embedding and tied output head.}
\label{tab:training}
\end{table}

All Group~A models (Qwen-SFT, our Lafa replication, and \ours{}) use the exact same Nemotron instruction-data configuration, effective batch size (96), maximum sequence length (798), and 120,000-update checkpoint budget (Tables~\ref{tab:training} and~\ref{tab:training_budget}). Eight devices, a per-device microbatch of four, and three gradient-accumulation steps give an effective batch size of 96, consuming 11.52M sequences (9.193B max-length slots). Cumulative non-padding token counters at the 120k checkpoint record 4.866B input tokens (prompt plus response, excluding padding), 3.716B NTP-supervised answer tokens, and 3.802B denoising-supervised tokens (including final-block EOS padding). \ours{} uses blocks of width 16 with offset zero, full-block and EOS-tail supervision, and no prefix-condition dropout during training.

Matrix parameters assigned to Muon~\citep{jordan2024muon} use momentum 0.95, Nesterov updates, and five Newton--Schulz iterations; auxiliary parameters use AdamW~\citep{loshchilov2019decoupled} with $\beta=(0.9,0.999)$. The model learning rates in Table~\ref{tab:training} remain constant after warmup. Base weight decay is 0.01, with zero-decay groups for added components and the noise proposal; the gradient-norm limit is 10. The noise-proposal location/scale and entropy learning rates are $10^{-6}$ and $10^{-5}$, respectively, with 5,000-update warmup.

Parameters and EMA weights are stored in FP32. Network computation uses BF16 mixed precision, while the embedding loss is computed in FP32. Training uses seed 42 and evaluation uses seed 1001.

The AR model has 596,049,920 parameters in total, including 155,582,464 frozen parameters in its causal embedding and tied output head. The \ours{} trainable count includes its three noise-proposal scalars and excludes the frozen causal embedding and head. In addition to causal prefix encoding, \ours{} computes denoising and embedding-reconstruction losses and, when self-conditioning is active, a preliminary forward pass.

\subsection{Cross-paper training budget comparison}
\label{app:training_budget}
To complement Section~\ref{sec:training_efficiency} and Figure~\ref{fig:token_efficiency}, Table~\ref{tab:training_budget} compiles the training stages, batch geometry, optimization-update counts, and diffusion-stage token budgets of our controlled Group~A models alongside the published continuous and masked diffusion references from Table~\ref{tab:main}.

\begin{table}[htbp]
\centering
\fontsize{8.1}{9.6}\selectfont
\setlength{\tabcolsep}{2.4pt}
\renewcommand{\arraystretch}{1.12}
\begin{tabularx}{\textwidth}{@{}l l >{\raggedright\arraybackslash}X c c c c@{}}
\toprule
Model & \shortstack{Init.\\/ scale} & Training stage \& data & \shortstack{Batch\\$\times$ len} & \shortstack{Updates\\ / epochs} & \shortstack{Diffusion\\tokens} & \shortstack{HE /\\GSM8K}\\
\midrule
\multicolumn{7}{@{}l}{\textbf{A. Controlled matched-budget setting: identical 120k updates, batch 96, max len 798, Nemotron SFT}}\\
\addlinespace[2pt]
Qwen-SFT & Qwen3-0.6B & Single-stage SFT (Nemotron) & $96\times 798$ & 120k & 4.87B$^{*}$ & 50.6 / 78.0\\
Lafa (repl.) & Qwen3-0.6B & Single-stage SFT (Nemotron) & $96\times 798$ & 120k & 4.87B$^{*}$ & 28.1 / 71.1\\
\rowcolor{accent!9}
\textbf{\ours{} + IAC} & \textbf{Qwen3-0.6B} & \textbf{Single-stage SFT (Nemotron)} & \textbf{$96\times 798$} & \textbf{120k} & \textbf{4.87B$^{*}$} & \textbf{52.4 / 78.9}\\
\midrule
\multicolumn{7}{@{}l}{\textbf{B. Published continuous diffusion and flow models}}\\
\addlinespace[2pt]
Lafa \citeyearpar{chavan2026lafa} & Qwen2.5-0.5B & SFT flow (Dolci-Instruct) & $384\times 512$--$1024$ & 5 ep (5--15) & $\sim$9B (9--27B) & 32.9 / 29.6\\
Lafa \citeyearpar{chavan2026lafa} & Qwen2.5-7B & SFT flow (Dolci-Instruct) & $384\times 512$--$1024$ & 5 ep (5--15) & $\sim$9B (9--27B) & 78.7 / 74.6\\
ELF-R-L \citeyearpar{li2026elfreg} & Scratch (0.65B)$^{\dagger}$ & Per-task flow (math / code) & $512\times {\le}1024$ & 12 ep ($\sim$56/64k) & 6.7B + 15.0B & 22.3 / 56.0\\
CEDR-L \citeyearpar{cheng2026cedr} & Scratch (0.64B)$^{\dagger}$ & Per-task 4-stage + RL & $512\times 1024$ & 21/14 ep + RL & n.r.\ ($>$230k) & 41.0 / 69.0\\
Sigma \citeyearpar{yang2026sigma} & 1T-tok AR (3B) & Cont.\ pretrain ($B=32$) & $512\times 4096$ & 150k & $>$300B (315B) & 59.5 / 84.5\\
Sigma \citeyearpar{yang2026sigma} & 1T-tok AR (8B) & Cont.\ pretrain ($B=32$) & $512\times 4096$ & 150k & $>$300B (315B) & 61.4 / 89.1\\
\midrule
\multicolumn{7}{@{}l}{\textbf{C. Published masked diffusion models}}\\
\addlinespace[2pt]
Dream-Inst.\ \citeyearpar{ye2025dream} & Qwen2.5-7B & Cont.\ pretrain + SFT & n.r. & PT + 3 ep & 580B + 1.8M$\times$3 & 55.5 / 81.0\\
LLaDA-Inst.\ \citeyearpar{nie2025llada} & Scratch (8B) & Pretrain + SFT & 1280$\times$4096 / 256 & $\sim$439k + 53k & 2.3T + 4.5M$\times$3 & 49.4 / 69.4\\
\bottomrule
\end{tabularx}
\caption{\textbf{Training data, optimization-iteration, and diffusion-stage token budgets across controlled and published models.} Group~A shares the exact same initialization backbone, Nemotron SFT stream, batch geometry, and 120,000-update budget (optimizer and parameter details appear in Table~\ref{tab:training}). Groups~B--C summarize published diffusion-stage recipes from the cited papers; all diffusion rows report verifier-free accuracy (rounded to one decimal from Table~\ref{tab:main}).}
\label{tab:training_budget}
\vspace{3pt}
\begin{minipage}{\textwidth}
\fontsize{7.9}{9.4}\selectfont
\textit{Budget accounting.} $^{*}$In Group~A, 120,000 updates at effective batch size 96 consume 11.52M sequences (9.19B max-length slots at cap 798). Exact cumulative non-padding input tokens (prompt + response, excluding padding) recorded at the 120k checkpoint total \textbf{4.866B} ($\approx$4.87B; mean length 422 tokens), comprising \textbf{3.716B} NTP-supervised answer tokens and \textbf{3.802B} denoising-supervised tokens (including final-block EOS padding). Lafa replication lists its verifier-free IAC score (36.6 / 72.7 with AR self-speculation). $^{\dagger}$ELF-R-L (formerly ELF-REG-L) and CEDR-L train separate task-specific models from scratch for math and code while leveraging frozen AR teachers during training (Qwen3-1.7B for ELF-R-L; Qwen3-4B for CEDR-L). ELF-R-L (v4, Table 8) uses the same prompt+response non-padding accounting, reporting 6.70B tokens on GSM8K and 14.96B on Code (21.65B combined). CEDR-L (v3, Table 1) trains 21 flow epochs ($\sim$100k updates on 2.43M math rows) + 30 prompt-MSE epochs + 600 NFT RL updates on GSM8K, and 14 flow epochs ($\sim$134k updates on 4.89M code rows) + 20 prompt-MSE epochs + 100 NFT RL updates on Code ($>$230k supervised flow updates combined; token totals not reported). Sigma-3B/8B entries correspond to the 150k-step (314.6B-token; $\sim$9.6k/19.2k GB200-h) checkpoints in Table~\ref{tab:main}. LLaDA-Instruct uses 130k H800-h for 2.3T-token pretraining and achieves 46.3 / 77.5 under block-32 decoding. AR-initialized models additionally benefit from prior AR pretraining, whereas scratch models do not.
\end{minipage}
\end{table}

\subsection{Generation settings}
\label{app:sampler}
\begin{table}[H]
\centering
\fontsize{8.5}{10.0}\selectfont
\renewcommand{\arraystretch}{0.98}
\begin{tabular}{ll}
\toprule
Control & Shared HumanEval / GSM8K configuration \\
\midrule
Evaluation weights & EMA .999 \\
Maximum proposal length & 16 tokens \\
Conditional grid points & 10 \\
Inference noise grid & Karras, $\rho=7$ (Eq.~\eqref{eq:karras_grid}) \\
Noise endpoints & $\gamma_{\max}=20.9067192078$, $\gamma_{\min}=2.9561402798$ \\
Clean posterior / SC temperature & 1.0 / 0.5 \\
Gated self-conditioning at inference & Disabled \\
Terminal / last-five-step mean NLL threshold & 0.02 / 0.05 \\
Mean-NLL target & Same final candidate token at all five steps \\
Truncation rule & Stop before the first threshold violation \\
Maximum first-position retries & 0 \\
Zero-length fallback & First token of current diffusion proposal \\
Terminal readout & Conditional raw-logit argmax \\
AR output-head calls in the main generator & 0 \\
\bottomrule
\end{tabular}
\caption{Primary \ours{} sampling settings shared by the two tasks. Self-speculation adds an AR verification stage. Endpoints are taken from the 120,000-update checkpoint. Sweep-specific temperatures, guidance scales, and secant settings are reported in Appendix~\ref{app:inference_search}.}
\label{tab:sampler}
\end{table}

The native noise endpoints and $K=10$ determine the Karras grid through Eq.~\eqref{eq:karras_grid}. The solver computes its correction coefficients from that grid using Eq.~\eqref{eq:secant}.

\subsection{Commitment semantics}
Both gates score the final candidate token at the same sequence position. The terminal NLL uses the last conditional distribution; the recent-mean NLL averages that token's NLL over the last five distributions, including the terminal one. A position is eligible while both quantities are at or below their thresholds. The first violation truncates the proposal before that position without editing earlier committed text. There are no retries in the reported configuration; if the first position fails the gates, the current proposal supplies a one-token fallback.

\subsection{Evaluation criteria and protocol}
\label{app:protocol}
We operationalize intelligence-task performance through executable program correctness and mathematical final-answer accuracy. All models in Group~A are evaluated at the 120,000-update checkpoint with thinking disabled, identical prompts, evaluation seed 1001, and a 798-token output cap. HumanEval uses the complete 164-problem suite \citep{chen2021humaneval}, generating one final program per problem and reporting single-sample pass@1. GSM8K uses all 1,319 test problems \citep{cobbe2021gsm8k} with normalized numeric exact match, extracting the last number after a \texttt{\#\#\#\#} marker when available and otherwise the last number in the response.

Execution tests and reference answers are used strictly after generation: they never select a proposal, determine its committed prefix, trigger a retry, or choose among completed answers, and the reported \ours{} configuration uses zero retries. Likewise, \emph{without AR verification} means that no AR/NTP output head checks or accepts \ours{}'s token proposals at inference; it permits pretrained AR initialization, causal context encoding, and auxiliary NTP supervision during training. Appendix~\ref{app:inference_search} reports an accompanying 62-configuration HumanEval sweep exploring sampler temperatures, prefix guidance scales, and secant settings on the same frozen checkpoint.

\clearpage
\section{Supplementary Generation Comparisons}
\label{app:fixed_lafa}
\subsection{Fixed 16-token \ours{} versus Lafa}
Table~\ref{tab:fixed_lafa} compares fixed-block \ours{} with the supplied Lafa replication configurations under the same Qwen3-0.6B initialization and SFT-data setting. \ours{} jointly denoises $B=16$ positions and commits the full block, $L=16$, subject to stopping and the output cap. This configuration does not use IAC's truncation gates.

\begin{table}[H]
\centering
\fontsize{8.5}{10.5}\selectfont
\setlength{\tabcolsep}{3pt}
\renewcommand{\arraystretch}{1.18}
\begin{tabularx}{\textwidth}{@{}l X c c c@{}}
\toprule
Model & Commitment / configuration & \shortstack{AR token\\verification} & \shortstack{HumanEval\\pass@1 $\uparrow$} & \shortstack{GSM8K\\accuracy $\uparrow$}\\
\midrule
Lafa (replication) & Fixed commitment, $L=4$ & No & 41/164 (25.00\%) & 956/1,319 (72.48\%)\\
Lafa (replication) & Fixed commitment, $L=8$ & No & 44/164 (26.83\%) & 924/1,319 (70.05\%)\\
Lafa (replication) & IAC & No & 46/164 (28.05\%) & 938/1,319 (71.11\%)\\
Lafa (replication) & Self-spec. & Yes & 60/164 (36.59\%) & 959/1,319 (72.71\%)\\
\midrule
\rowcolor{accent!9}
\textbf{\ours{} (ours)} & \textbf{Fixed block, $B=L=16$} & \textbf{No} & \textbf{66/164 (40.24\%)} & \textbf{949/1,319 (71.95\%)}\\
\bottomrule
\end{tabularx}
\caption{\textbf{Fixed 16-token \ours{} compared with Lafa.} Entries give solved counts and percentages. All models use a nominal 0.6B initialization backbone; total capacities differ. Commitment policies are shown explicitly.}
\label{tab:fixed_lafa}
\end{table}

The fixed 16-token \ours{} row complements the adaptive \ours{} + IAC result in Table~\ref{tab:main}, while each Lafa row reflects its corresponding commitment policy. Published Lafa results at other scales appear in Table~\ref{tab:main}.

\subsection{Effect of self-speculation}
\label{app:self_spec}
Table~\ref{tab:self_spec} compares IAC generation with self-speculative decoding. The two \ours{} configurations share the reported denoising settings; the self-speculative variant adds AR verification of the proposed tokens.

\begin{table}[H]
\centering
\fontsize{8.5}{10.5}\selectfont
\setlength{\tabcolsep}{3pt}
\renewcommand{\arraystretch}{1.18}
\begin{tabularx}{\textwidth}{@{}l X c c c@{}}
\toprule
Model & Generation / configuration & \shortstack{AR token\\verification} & \shortstack{HumanEval\\pass@1 $\uparrow$} & \shortstack{GSM8K\\accuracy $\uparrow$}\\
\midrule
\rowcolor{accent!9}
\textbf{\ours{} (ours)} & \textbf{IAC} & \textbf{No} & \textbf{86/164 (52.44\%)} & \textbf{1,040/1,319 (78.85\%)}\\
\ours{} (ours) & IAC + Self-spec. & Yes & 85/164 (51.83\%) & 1,034/1,319 (78.39\%)\\
\midrule
Lafa (replication) & IAC & No & 46/164 (28.05\%) & 938/1,319 (71.11\%)\\
Lafa (replication) & Self-spec. & Yes & 60/164 (36.59\%) & 959/1,319 (72.71\%)\\
\bottomrule
\end{tabularx}
\caption{\textbf{Self-speculation comparison.} All rows use the nominal 0.6B initialization backbone and the same SFT-data setting. The verifier-free \ours{} + IAC configuration supplies the paper's main result.}
\label{tab:self_spec}
\end{table}

\ours{} + IAC solves one more HumanEval problem and six more GSM8K problems than its self-speculative counterpart, whereas Lafa relies on self-speculation to improve over its IAC configuration on both tasks.

\clearpage
\subsection{Inference-search protocol}
\label{app:inference_search}
We evaluate 62 sampler configurations using one frozen 120,000-update checkpoint and EMA 0.999. All runs use the complete 164-problem HumanEval benchmark, one answer per problem, seed 1001, thinking-off prompts, a 798-token cap, proposal width 16, and zero retries. Karras sampling uses ten conditional points, $\rho=7$, and the checkpoint-native endpoints in Appendix~\ref{app:guidance}. The score temperature is one, stochastic churn is zero, inference self-conditioning is ungated, and no AR verification is used. The sweep performs 10,168 answer generations and no training updates.

The search is staged, as summarized in Table~\ref{tab:search_design}. Stage 1 varies self-conditioning temperature, guidance, and the secant switch at $T_{\rm clean}=1$. Stage 2 selects one parent per secant branch and varies clean temperature. Stage 3 applies the two-threshold commitment rule in Eq.~\eqref{eq:length} to the two highest-ranked distinct fixed-commitment configurations. A token is accepted only if its terminal NLL is at most 0.02 and its last-five-step mean NLL is at most 0.05; either threshold violation truncates the proposal before that position. Ranking uses solved count, then lower NFE per visible token, then a deterministic configuration-label tie-break.

\begin{table}[H]
\centering\small
\begin{tabular}{@{}cp{0.78\textwidth}r@{}}
\toprule
Stage & Varied parameters & Runs\\
\midrule
1 & $T_{\rm SC}\in\{0.25,0.5,0.75,1\}$; $w\in\{1,\ldots,6\}$; $S\in\{0,1\}$ & 48\\
2 & $T_{\rm clean}\in\{0.5,0.75,1.25,1.5,1.75,2\}$; two parents & 12\\
3 & Two selected parents with NLL thresholds 0.02 and 0.05 & 2\\
\bottomrule
\end{tabular}
\caption{Completed inference-search design. $S=1$ enables the posterior secant correction, adding no model forwards. Stages 1--2 use fixed 16-token commitment. The $T_{\rm clean}=1$ parent results are reused rather than rerun in Stage 2.}
\label{tab:search_design}
\end{table}

\subsection{Two-dimensional parameter sweeps}
Tables~\ref{tab:search_all} and~\ref{tab:search_secant_on} arrange the 48 Stage 1 results by self-conditioning temperature and guidance, separately for each secant setting. Table~\ref{tab:search_clean} shows the clean-temperature sweep for the two selected parents. These tables cover the 60 fixed-commitment configurations from Stages 1--2. Cells report HumanEval solved counts and percentages; bold marks the best score in each table. All runs share the seed, task set, and checkpoint.

\begin{table}[H]
\centering
\small
\setlength{\tabcolsep}{4pt}
\renewcommand{\arraystretch}{1.18}
\begin{tabular*}{\textwidth}{@{\extracolsep{\fill}}lcccccc@{}}
\toprule
$T_{\rm SC}\backslash w$ & $1$ & $2$ & $3$ & $4$ & $5$ & $6$\\
\midrule
0.25 & 62 (37.80) & 60 (36.59) & 61 (37.20) & 62 (37.80) & \textbf{63 (38.41)} & 61 (37.20)\\
0.5 & 59 (35.98) & 59 (35.98) & 58 (35.37) & 61 (37.20) & 58 (35.37) & 56 (34.15)\\
0.75 & 54 (32.93) & 51 (31.10) & 49 (29.88) & 51 (31.10) & 47 (28.66) & 53 (32.32)\\
1 & 22 (13.41) & 24 (14.63) & 25 (15.24) & 27 (16.46) & 22 (13.41) & 24 (14.63)\\
\bottomrule
\end{tabular*}
\caption{Secant off: self-conditioning temperature $T_{\rm SC}$ $\times$ guidance $w$. Fixed $T_{\rm clean}=1$, $S=0$, and commitment length 16. Cells give solved counts /164 (\%).}
\label{tab:search_all}
\end{table}

\begin{table}[H]
\centering
\small
\setlength{\tabcolsep}{4pt}
\renewcommand{\arraystretch}{1.18}
\begin{tabular*}{\textwidth}{@{\extracolsep{\fill}}lcccccc@{}}
\toprule
$T_{\rm SC}\backslash w$ & $1$ & $2$ & $3$ & $4$ & $5$ & $6$\\
\midrule
0.25 & 60 (36.59) & 60 (36.59) & \textbf{62 (37.80)} & 61 (37.20) & \textbf{62 (37.80)} & 59 (35.98)\\
0.5 & 58 (35.37) & 59 (35.98) & 56 (34.15) & 57 (34.76) & 57 (34.76) & 58 (35.37)\\
0.75 & 52 (31.71) & 48 (29.27) & 47 (28.66) & 48 (29.27) & 48 (29.27) & 45 (27.44)\\
1 & 25 (15.24) & 25 (15.24) & 27 (16.46) & 23 (14.02) & 25 (15.24) & 24 (14.63)\\
\bottomrule
\end{tabular*}
\caption{Secant on: self-conditioning temperature $T_{\rm SC}$ $\times$ guidance $w$. Fixed $T_{\rm clean}=1$, $S=1$, and commitment length 16. Cells give solved counts /164 (\%).}
\label{tab:search_secant_on}
\end{table}

\begin{table}[H]
\centering
\small
\setlength{\tabcolsep}{4pt}
\renewcommand{\arraystretch}{1.18}
\begin{tabular*}{\textwidth}{@{\extracolsep{\fill}}lcc@{}}
\toprule
$T_{\rm clean}$ & $S=0,\ w=5$ & $S=1,\ w=3$\\
\midrule
0.5 & 62 (37.80) & 61 (37.20)\\
0.75 & \textbf{64 (39.02)} & 62 (37.80)\\
$1^{\dagger}$ & 63 (38.41) & 62 (37.80)\\
1.25 & 61 (37.20) & 63 (38.41)\\
1.5 & 62 (37.80) & 61 (37.20)\\
1.75 & 57 (34.76) & 59 (35.98)\\
2 & 55 (33.54) & 56 (34.15)\\
\bottomrule
\end{tabular*}
\caption{Clean temperature $\times$ selected parent configuration. Fixed $T_{\rm SC}=0.25$ and commitment length 16. $\dagger$ reuses Stage 1 results; the other 12 cells are new Stage 2 evaluations. Cells give solved counts /164 (\%).}
\label{tab:search_clean}
\end{table}

\subsection{Block-64 Karras-10 self-speculation and single-token repair}
\label{app:b64_spec}
To complement Section~\ref{sec:efficiency_potential}, this subsection documents the complete five-configuration verification and single-token repair study on the $B=64$ \ours{} checkpoint.

\paragraph{Checkpoint, sampling schedule, and evaluation protocol.}
We evaluate a single fixed 120,000-update checkpoint trained with block width $B=64$ under the same dual-branch Qwen3-0.6B initialization and Nemotron thinking-off data configuration as Table~\ref{tab:training}, using EMA-0.999 weights.
Each proposal jointly denoises all 64 positions on the Karras $\rho=7$ grid (Eq.~\eqref{eq:karras_grid}) with $K=10$ conditional evaluations (nine Euler state transitions followed by one terminal network evaluation, with no zero-noise endpoint and no Heun correction).
Noise endpoints are read from the checkpoint's learned schedule at quantiles $1-10^{-5}$ and $10^{-5}$, yielding $\gamma_{\max}=19.9556388855$ and $\gamma_{\min}=3.1517946720$.
Unlike the guided $B=16$ decoder, drafting here uses no prefix guidance ($w=1$), no secant extrapolation ($S=0$), score temperature 1, zero churn, clean-posterior and self-conditioning temperatures $T_{\rm clean}=T_{\rm SC}=0.5$, and terminal raw-logit argmax readout; proposals containing a stop token are truncated at its first occurrence.
We evaluate the full 164-problem HumanEval suite (max 512 new tokens, isolated execution with a 3-second timeout, pass@1) and the full 1,319-problem zero-shot GSM8K test set (max 798 new tokens, Nemotron thinking-off chat template instructing step-by-step reasoning ending with \texttt{\#\#\#\# <number>}; numeric exact match prioritizing \texttt{\#\#\#\#}, pure-numeric \texttt{\textbackslash boxed}/\texttt{\textbackslash fbox}, then the last number).
Every configuration generates one answer per problem with fixed request seed 1001 (7,415 generations total).
Both the diffusion branch and the causal NTP branch maintain request-level cross-proposal prefix KV caches, rolling back to the longest committed prefix and recomputing affected suffixes after rejection or repair.

\paragraph{NTP verification rules and single-token internal repair.}
Given committed prefix $c$ and draft block $d_1,\ldots,d_m$ ($m\le 64$), the causal prefix branch computes temperature-1 next-token distributions $P_i(v)=P_{\rm NTP}(v\mid c,d_1,\ldots,d_{i-1})$ in one parallel causal forward pass.
We compare five verification policies:
\begin{itemize}
    \item \emph{Greedy (no repair)}: accepts $d_i$ iff $d_i=\arg\max_v P_i(v)$, stopping at the first rejection. If position $1$ is rejected, one NTP greedy fallback token is emitted to guarantee progress (excluded from $\mathrm{AL}$).
    \item \emph{Top-$p$ nucleus check ($p\in\{0.5,0.6\}$, no repair)}: defines $S_p(P_i)$ as the smallest vocabulary prefix sorted in descending probability whose cumulative mass reaches $p$, and accepts $d_i\in S_p(P_i)$ (checking membership rather than resampling accepted tokens), again using one NTP greedy fallback upon position-1 rejection.
    \item \emph{Top-$p$ with single-token internal repair ($p\in\{0.5,0.6\}$, $\le 1$ repair)}: when the first rejection occurs at an interior slot $j>1$, commits $d_1,\ldots,d_{j-1}$, samples one replacement token $\tilde d_j\sim\widetilde P_j(v)\propto P_j(v)\mathbf{1}[v\in S_p(P_j)]$ (using an independent RNG stream seeded at $\text{seed}+1{,}000{,}003$), retains the original draft suffix $d_{j+1},\ldots,d_m$, and runs at most one second NTP verification pass conditioned on $(c,d_1,\ldots,d_{j-1},\tilde d_j)$ without re-running denoising. First-position rejections use the greedy fallback without repair, and no configuration appends an extra bonus token.
\end{itemize}
Because Top-$p$ membership checking and single-token repair do not apply rejection-sampling probability ratios or residual-distribution corrections, they allow the output distribution to depart from exact speculative sampling~\citep{leviathan2023speculative}; only greedy verification reproduces the NTP greedy trajectory.

\paragraph{Metrics and full results.}
Let $R_q$ be the number of proposals for problem $q$ and $A_{q,r}$ the number of accepted original draft tokens in proposal $r$ (including re-verified original draft suffixes after repair, and excluding replacement tokens, first-position fallbacks, and bonus tokens).
We report pooled acceptance length $\mathrm{AL}=\sum_{q,r} A_{q,r}/\sum_q R_q$, first-rejection prefix $\mathrm{AL}_{\rm prefix}=(A-S)/R$, directly recovered suffix $S/R$, and actual committed length $\mathrm{CL}=(A+U+F)/R$ (including $U$ repair tokens and $F$ first-position fallbacks).
Tables~\ref{tab:b64_full} and~\ref{tab:b64_repair} summarize all five configurations and the paired repair breakdown.

\begin{table}[H]
\centering
\fontsize{8.5}{10.5}\selectfont
\setlength{\tabcolsep}{4pt}
\renewcommand{\arraystretch}{1.15}
\begin{tabularx}{\textwidth}{@{}l X c c c c@{}}
\toprule
NTP verification & Internal repair & \shortstack{HumanEval\\AL $\uparrow$} & \shortstack{HumanEval\\pass@1 $\uparrow$} & \shortstack{GSM8K\\AL $\uparrow$} & \shortstack{GSM8K\\accuracy $\uparrow$}\\
\midrule
Greedy & None & 15.97 & 85/164 (51.83\%) & 13.98 & 1,015/1,319 (76.95\%)\\
Top-$p$ 0.5 & None & 18.39 & 85/164 (51.83\%) & 15.31 & 1,019/1,319 (77.26\%)\\
Top-$p$ 0.5 & $\le 1$ repair & 25.77 & 84/164 (51.22\%) & 22.39 & 1,024/1,319 (77.63\%)\\
Top-$p$ 0.6 & None & 21.37 & 82/164 (50.00\%) & 18.53 & 1,025/1,319 (77.71\%)\\
\rowcolor{accent!9}
\textbf{Top-$p$ 0.6} & \textbf{$\le 1$ repair} & \textbf{28.33} & \textbf{82/164 (50.00\%)} & \textbf{25.78} & \textbf{1,028/1,319 (77.94\%)}\\
\bottomrule
\end{tabularx}
\caption{\textbf{Full five-configuration verification and repair sweep for \ours{} ($B=64$, Karras 10-NFE, EMA-0.999 120k checkpoint).} $\mathrm{AL}$ counts accepted original draft tokens per proposal, excluding repair, fallback, and bonus tokens.}
\label{tab:b64_full}
\end{table}

\begin{table}[H]
\centering
\fontsize{8}{10}\selectfont
\setlength{\tabcolsep}{3pt}
\renewcommand{\arraystretch}{1.15}
\begin{tabular*}{\textwidth}{@{\extracolsep{\fill}}lccccccc@{}}
\toprule
Dataset & Top-$p$ & \shortstack{$\Delta\mathrm{AL}$\\(rel.\ gain)} & \shortstack{$\Delta\text{Acc}$ (pp)\\{[95\% CI]}} & \shortstack{First-rej.\\prefix} & \shortstack{Recovered\\suffix} & \shortstack{Committed\\CL} & \shortstack{NTP passes\\per round}\\
\midrule
HumanEval & 0.5 & $+7.38$ ($+40.12\%$) & $-0.61$ $[-4.27,\,+3.06]$ & 22.94 & 2.83 & 26.50 & 1.64\\
HumanEval & 0.6 & $+6.96$ ($+32.56\%$) & $+0.00$ $[-3.05,\,+3.05]$ & 25.56 & 2.76 & 29.03 & 1.63\\
GSM8K & 0.5 & $+7.09$ ($+46.30\%$) & $+0.38$ $[-0.76,\,+1.59]$ & 20.33 & 2.06 & 23.22 & 1.72\\
GSM8K & 0.6 & $+7.24$ ($+39.09\%$) & $+0.23$ $[-1.06,\,+1.44]$ & 23.43 & 2.35 & 26.57 & 1.70\\
\bottomrule
\end{tabular*}
\caption{\textbf{Paired effect and verification overhead of single-token internal repair.} $\Delta\mathrm{AL}$ and $\Delta\text{Acc}$ compare each repaired configuration against its matched un-repaired Top-$p$ baseline. Percentile 95\% confidence intervals use 2,000 problem-level paired bootstrap resamples (seed 1,921,121) over fixed single-seed generations; all intervals include zero.}
\label{tab:b64_repair}
\end{table}

\paragraph{Mechanism and scope.}
As shown in Table~\ref{tab:b64_repair}, single-token repair directly salvages 2.06--2.83 original draft suffix tokens per proposal, which is smaller than the overall 6.96--7.38-token $\mathrm{AL}$ gain over the un-repaired Top-$p$ baseline.
This difference reflects trajectory-level coupling: accepting a repaired token and its verified suffix shifts subsequent committed prefixes, proposal boundaries, and downstream conditional contexts across the sequence, so the full $\mathrm{AL}$ increase should not be attributed solely to same-proposal suffix recovery.
Every repair configuration keeps denoising cost fixed at 10 denoising evaluations per proposal while raising mean NTP verification passes from 1.00 to 1.63--1.72 per proposal.
Because these runs use a single generation seed under concurrent multi-worker evaluation, they establish high block-level draft utilization and accuracy stability within bootstrap noise rather than formal accuracy equivalence or end-to-end wall-clock speedup.

\end{document}